\documentclass[letterpaper]{article} % DO NOT CHANGE THIS
\usepackage[preprint]{aaai2027}
\usepackage[hyphens]{url}  % DO NOT CHANGE THIS
\usepackage{graphicx} % DO NOT CHANGE THIS
\usepackage{natbib}  % DO NOT CHANGE THIS AND DO NOT ADD ANY OPTIONS TO IT
\usepackage{caption} % DO NOT CHANGE THIS AND DO NOT ADD ANY OPTIONS TO IT
\usepackage{amsmath,amssymb,amsthm,mathtools}
\usepackage{algorithm}
\usepackage{algorithmic}
\usepackage{booktabs}

\newtheorem{assumption}{Assumption}

\newtheorem{theorem}{Theorem}

\newtheorem{corollary}{Corollary}

\newcommand{\R}{\mathbb{R}}
\newcommand{\E}{\mathbb{E}}
\newcommand{\calA}{\mathcal{A}}
\newcommand{\calF}{\mathcal{F}}
\newcommand{\calQ}{\mathcal{Q}}
\newcommand{\calX}{\mathcal{X}}

\newcommand{\argmax}{\operatorname*{arg\,max}}

\newcommand{\minimize}{\mathop{\rm minimize}}
\newcommand{\subjecto}{\mathop{\rm subject\;to}}

\usepackage{newfloat}
\usepackage{listings}
\DeclareCaptionStyle{ruled}{labelfont=normalfont,labelsep=colon,strut=off} % DO NOT CHANGE THIS
\floatstyle{ruled}
\newfloat{listing}{tb}{lst}{}
\floatname{listing}{Listing}

\usepackage{booktabs}
\usepackage{xcolor}

\title{Constrained Online Feature Refreshing for Distributed Inference with Stale Inputs}
\author{
    Min-Su Kim\textsuperscript{\rm 1}\equalcontrib,
    Seong-Ho Park\textsuperscript{\rm 1}\equalcontrib,
    Hyun-Suk Lee\textsuperscript{\rm 1,\rm 2}\corresponding
}

\affiliations{
    \textsuperscript{\rm 1}Department of AI \& Robotics, Sejong University, Seoul, Republic of Korea\\
    \textsuperscript{\rm 2}AI Robotics Institute (AIRI), Sejong University, Seoul, Republic of Korea\\
    \{minsukim, shneal\}@sju.ac.kr, hyunsuk@sejong.ac.kr
}

\begin{document}

\maketitle

\begin{abstract}
Refreshing every feature before each prediction is costly when features are distributed across sensors, edge devices, agents, or remote feature stores. We study which stale features an inference node should refresh online under a communication budget when predicting from a cached vector. Freshness-based scheduling focuses on information age, while active feature acquisition typically treats features as one-shot missing variables. Local sensitivity and stale-gap growth bounds define an ideal stale-risk reduction reward. Since this reward is generally unknown before scheduling, our Lagrangian primal-dual algorithm uses bounded plug-in estimates of the corresponding scores. A priced trajectory-conditioned average-budget benchmark evaluates alternative actions on the scheduler-induced staleness trajectory. We bound the ideal reward gap by an online primal-dual optimization term plus a plug-in reward-error term uniform over feasible actions, without assuming any particular hand-crafted freshness or feature-importance surrogate is correct. In the linear random-walk case, the oracle score reduces to an AoI-like prediction-aware freshness score. Synthetic experiments validate the separation and budget regulation. On the CHL water-quality dataset, the proposed scheduler achieves 33.1\% lower normalized stale-input prediction discrepancy than LinUCB under the same communication budget.
\end{abstract}

% Uncomment the following to link to your code, datasets, an extended version or similar.
% You must keep this block between (not within) the abstract and the main body of the paper.
\begin{links}
    \link{Code}{https://github.com/kmsuysh/FSR-PS}
\end{links}

\section{Introduction}
Many deployed inference systems consume features generated outside the model-serving node, as in distributed sensing, wearable monitoring, cooperative perception, and online feature stores. Feature-store systems separate offline training data from low-latency online serving and support training--serving consistency and point-in-time correctness \citep{delarua2024hopsworks}. Yet their online features may originate from geographically distributed sensors, edge devices, or remote stores that are costly or unreliable to query. The serving node must then predict from a cache and choose a limited subset of sources to refresh.

Cached inference differs from both feature selection and active feature acquisition. The predictor and feature set are fixed. Only the availability of current feature values changes over time. Before observing those values, the scheduler selects refresh requests subject to stochastic failures, heterogeneous costs, and a long-term average communication constraint. Active feature acquisition, by comparison, usually reveals missing or costly features for a single instance \citep{saar2009active,shim2018joint,covert2023learning,rahbar2023efficient,afaSurvey2025}. Repeated inference makes each refresh decision part of an evolving cache-maintenance problem.

Age of Information (AoI) measures how long ago a source was updated, and remote-estimation work relates update timing to reconstruction error for time-varying processes \citep{kaul2012real,yates2021age,sun2020sampling,ornee2023aoi}. These metrics do not by themselves capture how input staleness propagates through a fixed predictor. The effect of a stale feature depends on predictor sensitivity and source variation as well as age. Communication-efficient edge AI addresses model partitioning, early exits, co-inference, and feature compression \citep{teerapittayanon2016branchynet,kang2017neurosurgeon,li2018edgent,eshratifar2019bottlenet,shi2020communication,yang2020communication}, but focuses on model execution or representation transmission. It does not provide a scheduling objective for task-dependent refreshes whose current values are hidden before the decision and whose cost is constrained in the long-term average.

The prediction-relevant value of a refresh is unavailable when the scheduling decision is made. We address this missing information by distinguishing an ideal stale-risk objective from the score available to the scheduler. Local-sensitivity and stale-gap growth bounds define the ideal score $g_{k,t}$ and stale-risk reduction reward $r_t(q)$. The proposed Lagrangian primal-dual algorithm acts on a bounded nonnegative pre-decision estimate $\hat g_{k,t}$ and regulates communication through a virtual queue. We analyze the policy against a priced trajectory-conditioned average-budget benchmark on the scheduler-induced staleness trajectory. The analysis accommodates any admissible plug-in score and accounts explicitly for its uniform action-level reward error.

\paragraph{Contributions.}
\begin{enumerate}
    \item A constrained online formulation captures cached inference inputs, stochastic refresh success, heterogeneous costs, and a long-term average communication budget.

    \item Local sensitivity and stale-gap growth bounds yield the ideal stale-risk score $g_{k,t}$ and reward $r_t(q)$. For a Lagrangian primal-dual scheduler using bounded nonnegative plug-in estimates $\hat g_{k,t}$, the ideal reward-gap bound against a priced trajectory-conditioned average-budget benchmark separates into the primal-dual term $B/V$ and the plug-in reward-error term $2\Delta_T$. The expected average budget violation vanishes for fixed $V$.

    \item Synthetic experiments examine the reward-gap decomposition and budget regulation. A real distributed sensing benchmark measures prediction performance and communication cost on sensor traces.
\end{enumerate}

\section{Related Work}
Feature stores and ML platforms manage feature definitions, historical training data, and low-latency online serving, with emphasis on reuse, governance, training-serving consistency, and point-in-time correctness \citep{delarua2024hopsworks}. Active feature acquisition studies the trade-off between feature cost and prediction quality, often by sequentially revealing missing features for an individual instance \citep{saar2009active,lizotte2003budgeted,shim2018joint,covert2023learning,rahbar2023efficient,afaSurvey2025}. Data-stream variants also consider feature drift \citep{beyer2020active}. Communication-efficient edge inference instead reduces the cost of distributed model execution or transmitting intermediate representations through model partitioning, split inference, offloading, and compression \citep{teerapittayanon2016branchynet,kang2017neurosurgeon,li2018edgent,eshratifar2019bottlenet,shi2020communication,mwase2022communication,yang2020communication}.

Age of Information (AoI) measures the freshness of status updates \citep{kaul2012real,yates2021age}, while remote-estimation work connects sampling decisions to process reconstruction error \citep{ornee2023aoi,sun2020sampling}. 
In timely inference, AoI-based scheduling relates the age of observations to inference error. When age-dependent penalties are unknown, some approaches use inference-loss feedback to learn scheduling policies online. In our feature-level cache setting, age and observed variability indicate how much each feature may have changed since its last refresh, while feature-wise predictor sensitivity indicates how strongly that change may affect the prediction. Together, these quantities allow the scheduler to estimate each feature’s refresh value and prioritize updates without online inference-loss feedback.
The linear random-walk setting recovers an AoI-like prediction-aware freshness score as a special case. The setting considered here combines time-indexed features already present in a cache, stochastic refresh success, and a long-term average communication budget.

Application-specific scheduling methods often optimize a fixed time-aware feature-importance proxy. Long-term resource constraints connect such scheduling problems to Lyapunov optimization \citep{neely2010stochastic} and online optimization with long-term constraints \citep{mahdavi2012online,yi2021regret}. In the present setting, a virtual queue supplies the communication price, and each primal step maximizes estimated stale-risk reduction under that price. The ideal per-slot score, however, is unavailable before the refresh decision. This additional estimation layer distinguishes the problem from methods that optimize a fixed, directly available scheduling reward.

\section{Problem Formulation and Ideal Stale Risk}
This section formulates online refreshing with stale cached inputs and derives the ideal stale-risk reward used for scheduling. Proofs of both theorems are provided in Appendix. %~\ref{app:proofs}.

\subsection{System Model}
We consider a time-slotted system with $K$ distributed feature sources. At time $t$, the fresh feature vector is
\begin{equation}
    x_t=(x_{1,t},\ldots,x_{K,t})\in\calX\subseteq\R^K.
\end{equation}
The inference node stores a cached vector $\tilde x_t$. A fixed predictor $f:\calX\to\R^{d_{\mathrm{out}}}$, where $d_{\mathrm{out}}\ge 1$, produces vector-valued predictions; scalar prediction is the special case $d_{\mathrm{out}}=1$. Ideally, the reference prediction would be $f(x_t)$. However, after refresh decisions, the deployed prediction is $f(\tilde x_t^+)$, where $\tilde x_t^+$ denotes the post-refresh cache.

The refresh scheduler selects $q_t\in\{0,1\}^K$, where $q_{k,t}=1$ requests source $k$. The decision must lie in a possibly time-varying feasible set
\begin{equation}
    \calQ_t=\{q\in\{0,1\}^K: c_t^\top q\le b_t\},
\end{equation}
where $c_{k,t}\ge0$ is the refresh cost and $b_t\ge0$, so the zero-refresh action is always feasible. A requested feature succeeds with conditional probability $p_{k,t}$. Let $\xi_{k,t}\in\{0,1\}$ denote the success indicator with $\E[\xi_{k,t}\mid\calF_t]=p_{k,t}$. We assume refresh success is conditionally independent of the unobserved stale gaps, equivalently the fresh feature values given the cache, conditional on $\calF_t$.

The post-refresh cache is
\begin{equation}
    \tilde x^+_{k,t}=q_{k,t}\xi_{k,t}x_{k,t}+(1-q_{k,t}\xi_{k,t})\tilde x_{k,t}.
\end{equation}
The age of feature $k$ evolves as
\begin{equation}
A_{k,t+1}=\begin{cases}
1, & q_{k,t}\xi_{k,t}=1,\\
A_{k,t}+1, & \text{otherwise}.
\end{cases}
\end{equation}
The pre-decision information $\calF_t$ contains the cache, ages, costs, link reliabilities, history, and any policy-internal random seed used before selecting $q_t$. It does not contain the fresh vector $x_t$ before the decision.

\subsection{Objective of Online Feature Refreshing}
The stale-input discrepancy is defined as
\begin{equation}
    \ell_t(q_t,\xi_t)=\frac12\left\|f(\tilde x_t^+)-f(x_t)\right\|_2^2.
\end{equation}
The original goal of online feature refreshing is to minimize the long-term degradation subject to a long-term average budget:
\begin{align}
\minimize_{\pi}~\quad & \limsup_{T\to\infty}\frac1T\sum_{t=1}^T\E[\ell_t(q_t,\xi_t)] \\
\subjecto\quad & \limsup_{T\to\infty}\frac1T\sum_{t=1}^T\E[c_t^\top q_t]\le\eta,\\
& q_t\in\calQ_t,\quad q_t\text{ is }\calF_t\text{-measurable}.
\end{align}
In this stochastic-control objective, each policy $\pi$ induces its own cache, age, and refresh-success trajectory. The expectations are taken over the corresponding exogenous feature process, refresh successes, and any policy randomization. Thus, the budget in this formulation is an expected long-term communication budget rather than a sample-path hard budget.
Because $x_t$ is hidden before scheduling, the per-slot degradation cannot be evaluated when $q_t$ is selected. We therefore derive a pre-decision upper bound on this degradation and use its estimated reduction as the online scheduling reward.

\subsection{Ideal Stale-Risk Scores}
Let $d_{k,t}=x_{k,t}-\tilde x_{k,t}$ be the pre-refresh stale gap. After the decision, the post-refresh stale gap is given by
\begin{equation}
    x_{k,t}-\tilde x^+_{k,t}=(1-q_{k,t}\xi_{k,t})d_{k,t}.
\end{equation}

To bound prediction degradation from reusing cached inputs, we relate each stale gap to its effect on the predictor output. Assumption~\ref{ass:sensitivity} bounds the effect of feature-wise input differences on the output, and Assumption~\ref{ass:stale-gap} bounds the history-conditioned mean-squared gap in terms of age and feature variability. Together, these bounds yield the ideal stale-risk scores used in the analysis. The scheduler can operate on plug-in estimates of these scores without computing either bound.

\begin{assumption}[Local prediction sensitivity]
\label{ass:sensitivity}
For each time $t$, there exist nonnegative $\calF_t$-measurable local sensitivity bounds $L_{k,t}$ and an $\calF_t$-measurable set $\mathcal N_t\subseteq\calX$ containing the conditional support of the fresh vector and every feasible post-refresh cache such that
\begin{equation}
    \left\|f(x)-f(x')\right\|_2^2
    \le
    \sum_{k=1}^K L_{k,t}^2(x_k-x'_k)^2,
    \quad \forall x,x'\in\mathcal N_t.
\end{equation}
\end{assumption}
For differentiable models, this is a pre-decision weighted-Lipschitz certificate over the conditional stale-to-fresh region traversed by the cache. A global weighted-Lipschitz bound is a sufficient special case. If only bounds on the Jacobian-column norms $\|\partial f(x)/\partial x_k\|_2$ are available, a coordinate-wise telescoping argument gives a possibly looser certificate. Neural-network Lipschitz estimation methods provide tools for constructing conservative sensitivity bounds \citep{scaman2018lipschitz}.

\begin{assumption}[Stale-gap growth]
\label{ass:stale-gap}
There are nondecreasing functions $\psi_k$ and nonnegative $\calF_t$-measurable variability terms $\vartheta_{k,t}$ such that
\begin{equation}
    \E[d_{k,t}^2\mid\calF_t]\le \psi_k(A_{k,t})\vartheta_{k,t}.
\end{equation}
\end{assumption}

Assumption 2 requires only a conditional second-moment envelope. It permits nonlinear and nonstationary dynamics without a Markov or Gaussian model. The function $\psi_k$ represents growth with age, and $\vartheta_{k,t}$ accounts for the current pre-decision variability scale. Bounded-increment and sub-Gaussian processes, for example, admit such age-dependent envelopes.

\begin{theorem}[Stale-input degradation upper bound]
\label{thm:degradation}
Under the system model and Assumptions 1 and 2, for any $\calF_t$-measurable $q_t\in\calQ_t$,
\begin{equation}
\E[\ell_t(q_t,\xi_t)\mid\calF_t]
\le
\frac{1}{2}\sum_{k=1}^K(1-q_{k,t}p_{k,t})g_{k,t},
\label{eq:degbound}
\end{equation}
where
\begin{equation}
    g_{k,t}=L_{k,t}^2\psi_k(A_{k,t})\vartheta_{k,t}.
\end{equation}
\end{theorem}

The theorem defines the ideal stale-risk score $g_{k,t}$. Refreshing feature $k$ reduces the residual bound by $p_{k,t}g_{k,t}$ in expectation. Therefore, define the ideal stale-risk reduction reward
\begin{equation}
    r_t(q)=\sum_{k=1}^Kq_kp_{k,t}g_{k,t}.
\label{eq:rtrue}
\end{equation}
Maximizing this reward is equivalent to minimizing the residual upper bound in \eqref{eq:degbound}.

The scalar-output linear random-walk model, corresponding to $d_{\mathrm{out}}=1$, provides a special case that connects the general score to an AoI-like coefficient. If $f(x)=w^\top x$ and $x_{k,t+1}=x_{k,t}+\sigma_k z_{k,t}$ with independent zero-mean unit-variance innovations, then $\E[d_{k,t}^2\mid\calF_t]=\sigma_k^2A_{k,t}$. Conditional cross terms vanish, so
\begin{equation}
\E[(f(x_t)-f(\tilde x_t^+))^2\mid\calF_t]
=
\sum_{k=1}^K(1-q_{k,t}p_{k,t})w_k^2\sigma_k^2A_{k,t}.
\end{equation}
Thus, the reward coefficient $p_{k,t}w_k^2\sigma_k^2A_{k,t}$ is recovered in this diagnostic model, which provides an environment where the oracle stale-risk and reward scores are known.

\section{Plug-in Primal-Dual Refreshing}
The ideal score $g_{k,t}$ is a well-defined oracle conditional score, but it is generally unknown to the algorithm. Let $\hat g_{k,t}$ be any bounded nonnegative $\calF_t$-measurable estimate and define
\begin{equation}
    \hat r_t(q)=\sum_{k=1}^Kq_kp_{k,t}\hat g_{k,t}.
\end{equation}
One possible implementation mirrors the factors in the ideal score:
\begin{equation}
    \hat g_{k,t}=\hat L_{k,t}^2\,\hat\vartheta_{k,t}\,\hat\psi_k(A_{k,t}).
\end{equation}
The sensitivity factor $\hat L_{k,t}$ may be obtained from a Jacobian-column norm, permutation importance, SHAP-style attribution, or a learned sensitivity predictor \citep{lundberg2017unified}. For scalar outputs, the Jacobian-column norm reduces to the magnitude of the corresponding partial derivative. The variability factor $\hat\vartheta_{k,t}$ may use an EWMA of observed increments or a learned drift estimator, and $\hat\psi_k$ encodes age-dependent mismatch growth. The multiplicative construction is optional. The algorithm and analysis admit any bounded nonnegative $\calF_t$-measurable plug-in estimate, including an additive score.

Following virtual-queue control for long-term average constraints~\citep{neely2010stochastic}, the scheduler maintains $Z_t\ge0$ as part of its pre-decision state:
\begin{equation}
    Z_{t+1}=\left[Z_t+c_t^\top q_t-\eta\right]^+.
\end{equation}
At each slot, the algorithm solves
\begin{equation}
    q_t\in\argmax_{q\in\calQ_t}\left\{V\hat r_t(q)-Z_t c_t^\top q\right\}.
\label{eq:policy}
\end{equation}
Here $V>0$ controls the reward--budget trade-off, and $Z_t/V$ is the communication price in the Lagrangian primal-dual update. Under uniform costs and a cardinality constraint, the rule selects the largest positive adjusted scores. Heterogeneous costs produce a knapsack problem.

\begin{algorithm}[t]
\caption{Plug-in Primal-Dual Feature Refreshing}
\label{alg:refresh}
\begin{algorithmic}[1]
\STATE Initialize cache $\tilde x_1$, ages $A_1$, queue $Z_1=0$.
\FOR{$t=1,2,\ldots,T$}
    \STATE Observe the pre-decision state $(\tilde x_t,A_t,p_t,c_t,Z_t,\text{history})$.
    \STATE Estimate stale-risk scores $\hat g_{k,t}$ and reward $\hat r_t(q)=\sum_kq_kp_{k,t}\hat g_{k,t}$.
    \STATE Select $q_t$ by \eqref{eq:policy}.
    \STATE Attempt refreshes; observe $\xi_{k,t}$ for selected features.
    \STATE Update cache and ages.
    \STATE Update $Z_{t+1}=[Z_t+c_t^\top q_t-\eta]^+$.
\ENDFOR
\end{algorithmic}
\end{algorithm}

\subsection{Theoretical Guarantees}
Assume $\eta\ge0$ and $0\in\calQ_t$ for all $t$. Let $R_{\max}$ and $C_{\max}$ be finite bounds such that $0\le r_t(q),\hat r_t(q)\le R_{\max}$ and $0\le c_t^\top q\le C_{\max}$ for all $q\in\calQ_t$. Define
\begin{equation}
    B=\frac12\max\{\eta^2,(C_{\max}-\eta)^2\}.
    \label{eq:drift-constant}
\end{equation}
Under general feature dynamics and partial observation, each policy’s refresh decisions shape its future cache, feature ages, and observation history. Because stale-risk scores depend on the cache and age, comparing policies on their own trajectories would require accounting for the resulting differences in future scores.
To isolate per-slot decision quality, we evaluate alternative actions on the pre-decision trajectory generated by Algorithm~\ref{alg:refresh}. A trajectory-conditioned rule may select a different $\calF_t$-measurable action on this fixed sequence, but it does not alter the cache, age, or queue values used in subsequent evaluations. Expectations in this subsection are over the algorithm-induced trajectory and any comparator randomization.

Let $\calA_{\eta}^{\rm tc}$ denote trajectory-conditioned benchmark action rules whose actions are $\calF_t$-measurable, lie in $\calQ_t$ almost surely, and satisfy the same expected average budget over the horizon,
\begin{equation}
\calA_{\eta}^{\rm tc}
=
\left\{
\alpha:
\begin{aligned}
&q_t^\alpha\in\calQ_t,\ q_t^\alpha\text{ is }\calF_t\text{-measurable for all }t,\\
&\frac1T\sum_{t=1}^T\E[c_t^\top q_t^\alpha]\le \eta
\end{aligned}
\right\}.
\end{equation}
This definition does not require $c_t^\top q_t^\alpha\le\eta$ at each time. A benchmark may spend more than $\eta$ in some slots and less in others, as long as its horizon-average expected cost satisfies the budget.

For any $\alpha\in\calA_{\eta}^{\rm tc}$, define its queue-weighted budget mismatch with respect to the algorithm's virtual queue as
\begin{equation}
    \Gamma_T(\alpha)=\frac{1}{VT}\sum_{t=1}^T
    \E\left[Z_t(c_t^\top q_t^\alpha-\eta)\right].
\end{equation}
The quantity $\Gamma_T(\alpha)$ measures how the comparator's temporal spending pattern aligns with the algorithm's queue prices. Positive contributions arise when the comparator spends above $\eta$ in slots with large $Z_t$. The term changes the benchmark value but imposes no additional feasibility condition. Define the best priced trajectory-conditioned reward as
\begin{equation}
    \bar r_{T,\rm tc}^\star
    =
    \sup_{\alpha\in\calA_{\eta}^{\rm tc}}
    \left\{
    \frac1T\sum_{t=1}^T\E[r_t(q_t^\alpha)]-\Gamma_T(\alpha)
    \right\}.
\end{equation}
Finally, define the average uniform plug-in error
\begin{equation}
    \Delta_T=\frac1T\sum_{t=1}^T\E\left[\sup_{q\in\calQ_t}|r_t(q)-\hat r_t(q)|\right].
\label{eq:deltat}
\end{equation}

\begin{theorem}[Plug-in primal-dual guarantee against priced trajectory-conditioned benchmarks]
\label{thm:plugin}
Run Algorithm~\ref{alg:refresh} with exact per-slot maximization. For any horizon $T$,
\begin{equation}
\frac1T\sum_{t=1}^T\E[r_t(q_t)]
\ge
\bar r_{T,\rm tc}^\star
-\frac{B}{V}
-2\Delta_T,
\label{eq:mainreward}
\end{equation}
Moreover, the expected average budget violation satisfies
\begin{equation}
\left[\frac1T\sum_{t=1}^T\E[c_t^\top q_t]-\eta\right]_+
\le
\frac{\E[Z_{T+1}]}{T}
\le
\sqrt{\frac{2(B+VR_{\max})}{T}}.
\label{eq:mainconstraint}
\end{equation}
Equivalently, $\E[Z_{T+1}^2]\le2T(B+VR_{\max})$, so the expected average budget violation vanishes for fixed $V$.
\end{theorem}

Theorem~\ref{thm:plugin} applies to any admissible plug-in score.
For the factorized estimator, $\Delta_T$ can remain small when training data reflect deployment conditions, feature changes are predictable from the observed history, and successful refreshes keep variability estimates current.
Persistent overestimation or underestimation of the expected stale-risk reduction can make $2\Delta_T$ the dominant term in the reward-gap bound.
The expected average budget-violation bound does not depend explicitly on $\Delta_T$.
Under the theorem’s assumptions, including bounded rewards and costs and the availability of the zero-refresh action, the expected average budget violation still vanishes as $O(T^{-1/2})$ for fixed $V$.

\subsection{End-to-End Prediction-Degradation Control}
For a trajectory-conditioned action rule $\alpha$, define the residual stale-risk objective
\begin{equation}
    U_T(\alpha)=\frac1T\sum_{t=1}^T\E\left[\sum_{k=1}^K(1-q_{k,t}^\alpha p_{k,t})g_{k,t}\right],
\end{equation}
with the convention that $U_T({\rm alg})$ uses the algorithm's action $q_t$. Let
\begin{equation}
    S_T=\frac1T\sum_{t=1}^T\E\left[\sum_{k=1}^Kg_{k,t}\right].
\end{equation}
For the trajectory-conditioned benchmark, let
\begin{equation}
    \bar U_{T,\rm tc}^\star
    =
    \inf_{\alpha\in\calA_{\eta}^{\rm tc}}
    \left\{
    U_T(\alpha)+\Gamma_T(\alpha)
    \right\}.
\end{equation}
Since $U_T(\alpha)=S_T-\frac1T\sum_{t=1}^T\E[r_t(q_t^\alpha)]$ on the trajectory-conditioned pre-decision sequence, $\bar U_{T,\rm tc}^\star=S_T-\bar r_{T,\rm tc}^\star$. Thus, reward optimality transfers directly to residual stale-risk optimality.

\begin{corollary}[Prediction-degradation upper-bound control]
Under Theorems~\ref{thm:degradation} and~\ref{thm:plugin},
\begin{equation}
\frac1T\sum_{t=1}^T\E[\ell_t(q_t,\xi_t)]
\le
\frac{1}{2}\left(\bar U_{T,\rm tc}^\star+\frac{B}{V}+2\Delta_T\right),
\end{equation}
where $\bar U_{T,\rm tc}^\star$ is the priced residual stale-risk objective of the best trajectory-conditioned average-budget benchmark evaluated on the algorithm-induced pre-decision trajectory.
\label{cor:degredation}
\end{corollary}

This corollary connects the analysis to the original degradation objective. The result controls degradation through the stale-risk upper bound.
Since the benchmark evaluates alternative actions on the scheduler’s trajectory, the bound does not quantify the gap in prediction degradation to the globally optimal dynamic policy operating on its own trajectory.

\FloatBarrier
\section{Experiments}

We evaluate prediction discrepancy and average communication cost on nonlinear synthetic data and real sensing traces. The supplement provides implementation details and additional theory diagnostics.

\paragraph{Baselines.}

In the experiments, Factorized Stale-Risk Plug-in Scheduler (\textbf{FSR-PS}) follows Algorithm~\ref{alg:refresh} using a score that combines prediction sensitivity, online temporal variability, and age-dependent staleness. Table~\ref{tab:ps_variants} summarizes FSR-PS and its single-factor ablations.
\begin{table}[t]
    \centering
    {\small
    \setlength{\tabcolsep}{4pt}
    \begin{tabular}{lccc}
        \toprule
        Policy & Sensitivity & Variability & Staleness \\
        \midrule
        FSR-PS & \checkmark & \checkmark & \checkmark \\
        Sens-PS & \checkmark & -- & -- \\
        Var-PS & -- & \checkmark & -- \\
        Age-PS & -- & -- & \checkmark \\
        \bottomrule
    \end{tabular}}
    \caption{Risk score factors in FSR-PS and its ablations.}
    \label{tab:ps_variants}
\end{table}
\textbf{Whittle} uses a Whittle-index AoI urgency score~\citep{yates2021age}, while \textbf{LinUCB} learns a contextual source-wise update value online~\citep{li2010contextual}. All controller-based policies share the feasible set, communication costs, Lagrangian budget controller, virtual-queue update, exact knapsack solver, and control parameter $V$. Only the source-wise score varies.

The score-free cardinality baselines are \textbf{Random}, which samples sources uniformly, and Round-Robin (\textbf{RR}), which follows a fixed cycle. The synthetic comparison also includes \textbf{Max-Age} and \textbf{Max-Age/Cost}, which rank sources by $A_{k,t}$ and $A_{k,t}/c_k$, respectively~\citep{kaul2012real}. For policies without average-budget control, a greedy heuristic selects fixed-cardinality operating points with comparable empirical costs.

\paragraph{Common Evaluation Protocol and Metrics.}
Within each experiment, policies share feature realizations, source costs, channel probabilities, and Bernoulli outcomes. Successful transmissions update the cache before evaluation. Each source's success probability varies by slot with long-term mean $\bar p=0.5$.

The primary metric is normalized stale-input prediction discrepancy. For policy $\pi$, let $\mathbf{x}_t$ be the fully fresh input and $\widetilde{\mathbf{x}}_{t}^{\pi,+}$ the cached input after the current-slot refresh outcomes. For the evaluation predictor $f_{\mathrm{eval}}$, we report
\begin{equation}
D^{\pi}
=
\frac{
\sum_{t=1}^{T}
 \left\|f_{\mathrm{eval}}(\mathbf{x}_t)-f_{\mathrm{eval}}(\widetilde{\mathbf{x}}_{t}^{\pi,+})\right\|_2^q
}{
\sum_{t=1}^{T}
 \left\|f_{\mathrm{eval}}(\mathbf{x}_t)\right\|_2^q
}.
\label{eq:normalized-stale-discrepancy}
\end{equation}
We report $D^\pi$ as a percentage, using $(f_{\mathrm{eval}},q)=(f^\star,2)$ for synthetic data and $(f,1)$ for real data. Captured Error Reduction (CER) measures priority alignment by normalizing the relevance captured by each policy's top three sources by that of the reference top three, with experiment-specific definitions in the supplementary material.

\begin{figure*}[t]
    \centering
    \includegraphics[width=\textwidth]{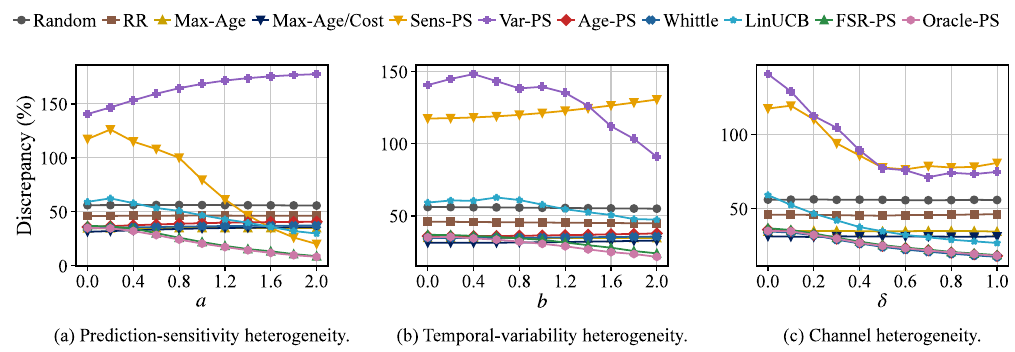}
    \caption{Normalized stale-input prediction discrepancy as sensitivity,
    variability, and channel heterogeneity vary.}
    \label{fig:nonlinear_parameter_sweeps}
\end{figure*}

\subsection{Synthetic Diagnostic with an Analytic Oracle}
In a controlled nonlinear environment, we compare FSR-PS with Oracle-PS at a representative operating point and evaluate FSR-PS as prediction sensitivity, temporal variability, and channel heterogeneity vary separately.

\paragraph{Synthetic Environment and Score Instantiation.}

The ground-truth predictor $f^\star:\mathbb{R}^K\to\mathbb{R}^K$ applies the smooth nonlinear transformation $\phi(x)=[x+\lambda\tanh(\kappa x)]/(1+\lambda)$ coordinate-wise, making local sensitivity state-dependent. It weights the transformed components by $\theta_k(a)$, obtained by softmax-normalizing a standardized sensitivity template, then couples the outputs through an orthogonal matrix $U$. Increasing $a$ concentrates the unit-sum sensitivity weights.

Each feature follows an independent stationary Gaussian AR(1) process with correlation $\rho$. We obtain the stationary variances $\tau_k^2(b)$ by applying an exponential tilt controlled by $b$ to a fixed standardized variability template and normalizing across features. Increasing $b$ spreads these variances while preserving their mean $\tau_0^2$. The innovation variance $\tau_k^2(b)(1-\rho^2)$ maintains the specified stationary variance for each feature.
For each feature, equally likely channel states $z_{k,t}\in\{-1,+1\}$ give success probability $p_{k,t}=1/2+(\delta/2)z_{k,t}$. Increasing $\delta$ widens the probability gap at a fixed mean of 0.5, from a homogeneous channel at $\delta=0$ to probabilities of 0 and 1 at $\delta=1$. We use $(a,b,\delta)=(1.5,1.5,0.8)$ for the representative comparison and vary one parameter at a time with the other two set to zero. Randomly drawn source costs and other fixed source-specific quantities are shared across policies and sweeps.

Oracle-PS computes the analytic stale-risk score using $f^\star$ and the
feature-process parameters. 
FSR-PS plug-in score combines static sensitivity derived from a learned predictor, online variability estimates, and an age factor. In the main synthetic experiments, this age factor uses the ground-truth AR(1) coefficient $\rho$ of the feature process. The supplementary material provides the detailed settings and reports a comparison in which $\rho$ is estimated separately for each feature from the training inputs.

\begin{table}[t]
    \centering
    {\small
    \setlength{\tabcolsep}{1mm}
    \begin{tabular}{lcccc}
    \toprule
    Policy
    & \shortstack{Disc.(\%) $\downarrow$}
    & Cost
    & AoI std
    & CER $\uparrow$\\
    \midrule    
    Random       & 54.46 & 3.120 & 0.609    & 0.124 \\
    RR           & 45.08 & 3.118 & 0.277    & 0.118 \\
    Max-Age      & 33.92 & 3.118 & 0.096    & 0.218 \\
    Max-Age/Cost & 34.54 & 3.381 & 3.403    & 0.110 \\
    \midrule
    Sens-PS       & 26.81 & 3.000 & 1252.108 & 0.670 \\
    Var-PS        & 88.35 & 2.999 & 130.311   & 0.296 \\
    Age-PS        & 22.68 & 3.000 & 1.901    & 0.218 \\
    Whittle       & 21.26 & 3.000 & 1.123    & 0.218 \\
    LinUCB        & 18.82 & 3.000 & 7.543    & 0.798 \\
    FSR-PS        & 7.63  & 3.000 & 1176.651 & 0.991 \\
    Oracle-PS     & 7.25  & 3.000 & 1273.868 & 1.000 \\
    \bottomrule
    \end{tabular}
    }
    \caption{Main results in the synthetic diagnostic.}
    \label{tab:policy_performance_comparison_fresh}
\end{table}

\paragraph{Main Results.}

Table~\ref{tab:policy_performance_comparison_fresh} shows that FSR-PS approaches Oracle-PS in discrepancy and outperforms the other non-oracle policies at comparable average costs. Its near-oracle CER indicates that the plug-in score captures oracle priorities without the analytic score. LinUCB's relatively high CER but higher discrepancy suggests that identifying high-value sources alone does not ensure effective slot-by-slot prioritization. Age-PS achieves the lowest discrepancy among the ablations, but its gap to FSR-PS suggests that sensitivity and variability complement staleness.
Table~\ref{tab:policy_performance_comparison_fresh} also shows no monotone relationship between AoI dispersion and prediction quality. Policies with relatively uniform freshness can still incur high discrepancy, while FSR-PS, Oracle-PS, and Sens-PS exhibit large dispersion despite markedly different discrepancies. What matters is refreshing sources with high current stale risk.

\paragraph{Impact of Environmental Heterogeneity.}

Fig.~\ref{fig:nonlinear_parameter_sweeps}(a)--(c) show the effects of
prediction-sensitivity, temporal-variability, and channel heterogeneity,
respectively. As $a$ increases,
Sens-PS and contextual LinUCB improve overall. As $b$ increases, Var-PS and
LinUCB benefit, whereas Age-PS deteriorates despite tracking staleness. As
$\delta$ increases, controller-based policies exploit favorable channel
states, while the cardinality-based policies respond less. Across all three
variations, FSR-PS closely tracks Oracle-PS and consistently achieves lower
discrepancy than LinUCB. Heterogeneity benefits scheduling only when the decision rule identifies and exploits the component that varies.

The three parameters create diversity through different mechanisms. The
sensitivity parameter makes prediction impact uneven across features, the
variability parameter makes equally aged features accumulate stale risk at
different rates, and the channel parameter differentiates their current
deliverability. Age-PS and Whittle cannot exploit the first two differences
because age-based urgency encodes neither prediction impact nor feature
dynamics. Consistent with this limitation, Age-PS worsens as $b$ increases.
Whittle can nevertheless benefit from channel heterogeneity because the current
transmission-success probability enters the common controller directly.
LinUCB learns a contextual source-wise update value and captures part of the
resulting diversity gain. FSR-PS instead separates prediction sensitivity,
online variability, and accumulated staleness before combining the stale-risk
score with current channel reliability. Aligning each score component with a
distinct mechanism allows FSR-PS to exploit heterogeneity more consistently.
The uneven performance of all three single-factor ablations confirms that no
single component is sufficient across the three environments.

\subsection{Real Distributed Sensing Benchmark}

Using real multivariate traces, a fixed learned predictor, and no analytic stale-risk oracle, we evaluate FSR-PS at a representative budget and across budget levels.

\begin{table}[t]
    \centering
    {\small
    \setlength{\tabcolsep}{1mm}
    \begin{tabular}{lccccc}
        \toprule
        Policy
        & Disc.(\%)$\downarrow$
        & \shortstack{MAE ($\times 10^{-2}$)}$\downarrow$
        & Cost
        & CER$\uparrow$
        & Succ.$\uparrow$\\
        \midrule
        Random       & 14.54 & 2.523          & 1.186 & 0.082          & 0.077 \\
        RR           & 13.51 & 2.376          & 1.186 & 0.088          & 0.083 \\
        Sens-PS      & 23.35 & 3.494          & 1.182 & 0.161          & 0.280 \\
        Var-PS       & 15.53 & 2.759          & 1.181 & 0.348          & 0.373 \\
        Age-PS       & 10.68 & 2.064          & 1.182 & 0.093          & 0.191 \\
        Whittle      & 11.24 & 2.136          & 1.182 & 0.097          & 0.173 \\
        LinUCB       & 8.39  & 1.985          & 1.181 & 0.462          & 0.749 \\
        FSR-PS       & \textbf{5.61} & \textbf{1.843} & 1.182 & \textbf{0.718} & \textbf{0.914} \\
        \bottomrule
    \end{tabular}
    }
    \caption{Fixed-budget policy comparison on CHL.}
    \label{tab:real_benchmark}
\end{table}

\paragraph{Real Dataset and Score Instantiation.}

We treat the $K=29$ input features of the CHL water-quality dataset~\citep{mozo2022chlorophyll} as separate sources, retaining their observed temporal variation and cross-feature dependence.
A fixed, pre-trained soft sensor predicts contemporaneous chlorophyll. FSR-PS uses normalized absolute SHAP importance for sensitivity, an EWMA of squared measurement changes per elapsed slot for variability, and current AoI for staleness. We model packet delivery using simulated success probabilities and Bernoulli reception outcomes, with source-dependent transmission costs. With these randomly drawn costs held fixed, the default budget $\eta=1.18$ approximately matches the empirical average cost of Random and RR when each selects two sources per slot.
%The evaluation uses $T=40{,}000$ slots and $V=1{,}000$.

Because the ideal score $g_{k,t}$ is unavailable, Oracle-PS is not reported.
In addition to stale-input discrepancy and cost, we report the mean absolute error (MAE) of the post-refresh soft-sensor prediction.
On CHL, the positive marginal discrepancy reduction from counterfactually refreshing one source defines its retrospective oracle relevance. CER compares the relevance captured by the proxy-score top three with that of the oracle top three. Successful Recovery (Succ.) normalizes the success-probability-weighted relevance of scheduled sources by that of a cost-matched oracle using the same weighting. Both metrics are computed offline after each rollout and never enter the scheduling decisions.
The supplementary material provides further details on the CHL benchmark and reports experimental results on two additional datasets.

\paragraph{Main Results.}

Table~\ref{tab:real_benchmark} compares policies at nearly identical empirical costs, so performance differences reflect refresh prioritization. FSR-PS achieves the lowest discrepancy and MAE. Its leading CER indicates closer alignment with oracle marginal reductions, and its leading Succ. shows that this advantage persists under budget-constrained scheduling with heterogeneous channel reliability.

LinUCB ranks second on all four metrics, suggesting that contextual learning captures time-varying refresh opportunities. Among the ablations, Age-PS has the lowest discrepancy and MAE, while Var-PS has the highest CER and Succ. Age tracks staleness but misses which source matters most, variability detects change but omits sensitivity and age, and static sensitivity cannot reveal drift. Combining these signals improves both recovery and prediction.

\paragraph{Performance under different average budgets.}

\begin{figure}[t]
    \centering
    \includegraphics[width=0.87\columnwidth]
    {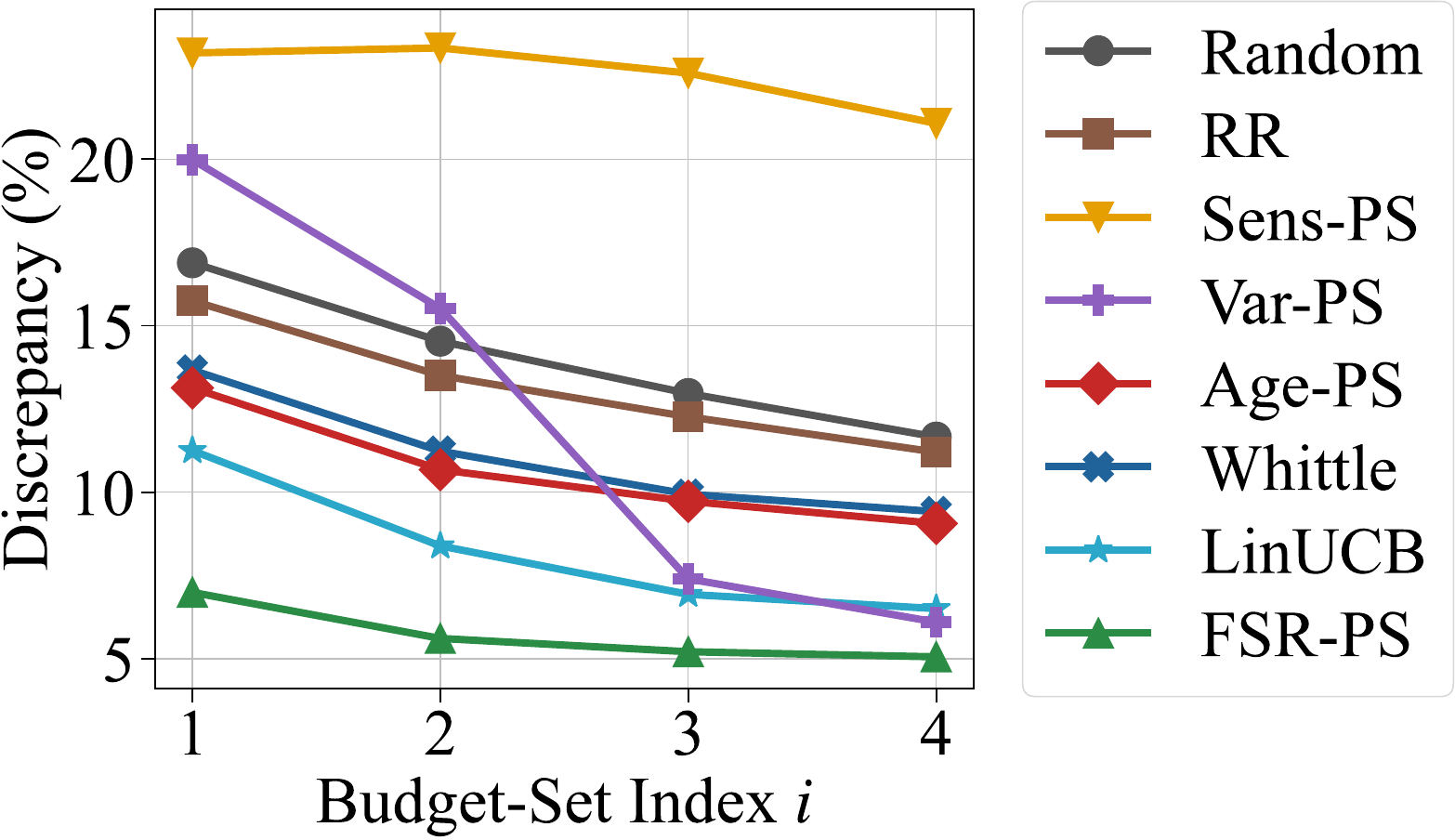}
    \caption{Normalized stale-input prediction discrepancy on CHL across matched average budgets.}
    \label{fig:percentile_real_budget_gap}
\end{figure}

We match four budget levels using $m\in\{1,2,3,4\}$ for Random and RR and $\eta\in\{0.60,1.18,1.77,2.37\}$ for controller-based policies.
Fig.~\ref{fig:percentile_real_budget_gap} shows that FSR-PS achieves the lowest discrepancy at every matched budget. Its margin is largest at the tightest budget, where a misranking displaces a high-value source. LinUCB is closest at lower budgets. At the highest budget, broader coverage compensates for incomplete scores, helping Var-PS become the closest competitor. Sens-PS changes little, consistent with static importance ignoring current drift and accumulated staleness.
We simulates separate feature requests without bundling, delays, or congestion. We leave validation in deployed sensing systems to future work.

\section{Discussion and Conclusion}
Feature refreshing is closed-loop because each action changes the cache-age state governing future stale risk. The priced trajectory-conditioned benchmark evaluates counterfactual actions on the fixed scheduler-induced trajectory while allowing uneven spending under the average budget.
The proposed plug-in primal-dual scheduler defines ideal stale-risk reduction
from local sensitivity and stale-gap growth but acts on bounded
application-specific estimates. The guarantee separates primal-dual
optimization error from plug-in reward error while ensuring vanishing expected
average-budget violation and upper-bounding prediction degradation. Synthetic
results show near-oracle prioritization as different forms of heterogeneity
vary. On real traces, FSR-PS has the lowest discrepancy across matched budgets and the lowest MAE at the representative budget. CER and Succ. support the intended selection mechanism.
%Extending the guarantee to
%dynamic policies with endogenous cache-age trajectories remains open.

\section*{Acknowledgments}
This work was supported in part by the National Research Foundation of Korea(NRF) grant funded by the Korea government(MSIT) (RS-2026-25482257), in part by the IITP(Institute of Information \& Coummunications Technology Planning \& Evaluation)-ITRC(Information Technology Research Center) grant funded by the Korea government(Ministry of Science and ICT)(IITP-2026-RS-2021-II211816), and in part by the Technology Innovation Program (RS-2022-00154678, Development of Intelligent Sensor Platform Technology for Connected Sensor) funded By the Ministry of Trade, Industry \& Energy(MOTIE, Korea). We thank all reviewers for their valuable comments and suggestions. The authors declare no financial conflicts of interest related to this work.

\bibliography{references}

% Check whether the conference requires a reproducibility checklist to be included in the paper.
% If so, you can uncomment the following line and ajust the path to include it.
% \input{ReproducibilityChecklist.tex}

\appendix
\section{Proofs}
\label{app:proofs}

\paragraph{Proof of Theorem~1}
By local prediction sensitivity,
\begin{equation}
\left(f(\tilde x_t^+)-f(x_t)\right)^2
\le \sum_{k=1}^KL_{k,t}^2(1-q_{k,t}\xi_{k,t})d_{k,t}^2.
\end{equation}
Taking conditional expectations and using the conditional independence of refresh success and stale gaps given $\calF_t$ yields
\begin{equation}
\E[(1-q_{k,t}\xi_{k,t})d_{k,t}^2\mid\calF_t]
=(1-q_{k,t}p_{k,t})\E[d_{k,t}^2\mid\calF_t].
\end{equation}
Assumption 2 gives the result.

\paragraph{Proof of Theorem~2}
The queue update gives the standard drift inequality
\begin{equation}
\frac12(Z_{t+1}^2-Z_t^2)\le B+Z_t(c_t^\top q_t-\eta).
\end{equation}
Because $q_t$ maximizes $V\hat r_t(q)-Z_tc_t^\top q$, for any benchmark action $q_t^\alpha$,
\begin{equation}
Z_t(c_t^\top q_t-\eta)-V\hat r_t(q_t)
\le
Z_t(c_t^\top q_t^\alpha-\eta)-V\hat r_t(q_t^\alpha).
\end{equation}
Taking expectations, summing over $t$, and telescoping yields
\begin{align}
\frac1T\sum_{t=1}^T\E[\hat r_t(q_t)]
&\ge
\frac1T\sum_{t=1}^T\E[\hat r_t(q_t^\alpha)]
-\frac{B}{V}
-\Gamma_T(\alpha) \nonumber\\
&\quad+
\frac{\E[Z_{T+1}^2]-Z_1^2}{2VT}.
\end{align}
Since $Z_1=0$ and the terminal term is nonnegative, we may drop it. The definition of $\Delta_T$ implies that replacing $\hat r_t$ by $r_t$ for both the algorithm reward and comparator reward changes the bound by at most $2\Delta_T$. Taking the supremum of the priced reward over $\alpha\in\calA_{\eta}^{\rm tc}$ yields 
\begin{equation}
\frac1T\sum_{t=1}^T\E[r_t(q_t)]
\ge
\bar r_{T,\rm tc}^\star
-\frac{B}{V}
-2\Delta_T.
\end{equation}

For the constraint, the queue recursion implies
\begin{equation}
    Z_{t+1}\ge Z_t+c_t^\top q_t-\eta.
\end{equation}
Summing over $t$ and using $Z_1=0$ gives
\begin{equation}
    Z_{T+1}\ge\sum_{t=1}^T(c_t^\top q_t-\eta).
\end{equation}
Taking expectations,
\begin{equation}
\frac1T\sum_{t=1}^T\E[c_t^\top q_t]-\eta
\le
\frac{\E[Z_{T+1}]}{T}.
\end{equation}
Applying the positive part gives the first inequality in 
\begin{equation}
\left[\frac1T\sum_{t=1}^T\E[c_t^\top q_t]-\eta\right]_+
\le
\frac{\E[Z_{T+1}]}{T}
\le
\sqrt{\frac{2(B+VR_{\max})}{T}}.
\end{equation}

For the second inequality, compare the primal step with the zero-refresh action. Since $0\in\calQ_t$ and $\hat r_t(0)=0$,
\begin{equation}
    Z_t c_t^\top q_t - V\hat r_t(q_t)\le0.
\end{equation}
Therefore,
\begin{align}
\frac12(Z_{t+1}^2-Z_t^2)
&\le B+Z_t(c_t^\top q_t-\eta) \nonumber\\
&=B+\left(Z_t c_t^\top q_t-V\hat r_t(q_t)\right)
  \nonumber\\
&\quad +V\hat r_t(q_t)-\eta Z_t \nonumber\\
&\le B+VR_{\max},
\end{align}
where we used $\eta\ge0$ and $Z_t\ge0$. Taking expectations and summing over $t$ gives $\E[Z_{T+1}^2]\le2T(B+VR_{\max})$ for $Z_1=0$. Jensen's inequality then gives $\E[Z_{T+1}]/T\le\sqrt{2(B+VR_{\max})/T}$, which completes \eqref{eq:mainconstraint}.

\section{Common Evaluation and Scheduling Protocol}
\label{app:common-evaluation}
This section defines the score processing, DPP-controlled policy execution, and evaluation procedure commonly applied to the nonlinear synthetic diagnostic and the real distributed sensing benchmark.
The two benchmarks differ in the predictor, feature process, and information available for computing source-wise raw scores.
However, DPP-controlled policies transform nonnegative source-wise raw priorities into a common normalized controller input and determine refresh actions under the same pre-decision information structure.
Accordingly, this section defines only these common processing and evaluation protocols, while the predictor, data-generating process, and benchmark-specific raw-score instantiations are described separately in the corresponding experimental sections.

\subsection{Common Score Processing and DPP Interface}
\label{app:score-normalization}

FSR-PS and its single-component ablations use prediction sensitivity, online temporal variability, and pre-decision AoI-based staleness as source-wise score components.
We describe how these components are computed in the nonlinear synthetic and real-data benchmarks.

\paragraph{Prediction-sensitivity component.}
For each experiment, let $S_k$ denote the nonnegative static prediction-sensitivity quantity computed for source $k$.
The Jacobian-column-energy definition used in the nonlinear synthetic diagnostic and the SHAP-based definition used in the real distributed sensing benchmark are specified in their respective experiment-specific implementation settings.
The source-wise sensitivity factor is sum-normalized as
\begin{equation}
    \widehat s_k
    =
    \frac{
        S_k
    }{
        \sum_{j=1}^{K}S_j+\epsilon
    }.
    \label{eq:common-sensitivity-normalization}
\end{equation}
Here, $\epsilon$ is a numerical safeguard and a small constant introduced to prevent division by zero when all raw priority scores are zero.
Accordingly, $\widehat s_k$ represents the prediction sensitivity of each source as its relative magnitude with respect to the total source sensitivity.

\paragraph{Staleness component.}

The current staleness of source $k$ is represented by its pre-decision AoI $A_{k,t}$, and the normalized AoI factor is defined as
\begin{equation}
    \widehat{a}_{k,t}
    =
    \frac{
        \min\{A_{k,t},A_{\max}\}
    }{
        A_{\max}
    }
    \label{eq:common-age-normalization}
\end{equation}
Here, $A_{\max}$ denotes the AoI normalization scale specified for each experiment.
The specific normalization function and scaling parameters may vary across experiments according to the AoI range and the intended score-processing scheme.

\paragraph{Online temporal-variability component.}

Let the cached measurement of source $k$ immediately before slot $t$ be the value received at its most recent successful refresh time $\tau_{k,t}^{-}$.
That is, $\widetilde x_{k,t}=x_{k,\tau_{k,t}^{-}}$, and the pre-decision AoI is given by $A_{k,t}=t-\tau_{k,t}^{-}$ according to the AoI update rule in the main text.
The temporal variability is updated only when a new measurement is observed through a successful refresh.
Upon a successful refresh of source $k$ at slot $t$, the variability observation is computed as follows:
\begin{equation}
    \nu_{k,t} =
    \begin{cases}
        \dfrac{(x_{k,t}-\widetilde{x}_{k,t})^2}
              {\max\{2(1-\rho^{A_{k,t}}),\,10^{-12}\}},
        & \text{synthetic}, \\[8pt]
        \dfrac{(x_{k,t}-\widetilde{x}_{k,t})^2}
              {\max\{A_{k,t},\,1\}},
        & \text{real data}.
    \end{cases}
    \label{eq:common-variability-observation}
\end{equation}
The synthetic benchmark normalizes the squared change by the AR(1) age factor, with $\rho$ denoting the AR(1) coefficient.
The real-data benchmark normalizes it by the number of elapsed slots.
Accordingly, substituting $\widetilde x_{k,t}=x_{k,\tau_{k,t}^{-}}$ and
$A_{k,t}=t-\tau_{k,t}^{-}$ shows that it is identical to the
edge-observed variability observation.

The online variability estimate is updated as
\begin{equation}
    \overline v_{k,t+1}
=
\begin{cases}
    (1-\beta_v)\overline v_{k,t}
    +\beta_v\nu_{k,t},
    &
    q_{k,t}\xi_{k,t}=1,
    \\[3pt]
    \overline v_{k,t},
    &
    q_{k,t}\xi_{k,t}=0
\end{cases}
    \label{eq:common-variability-ewma}
\end{equation}
That is, the variability estimate of a source whose refresh is unsuccessful is left unchanged, whereas a successfully received measurement updates the EWMA estimate and is reflected in the priority-score computation from the next slot onward.
The initial cached input is set to the fresh observation, and $\overline v_{k,0}$ is initialized according to the corresponding implementation setting.

The normalized temporal-variability factor is defined as
\begin{equation}
    \widehat v_{k,t}
    =
    \frac{
        \min\{
            \max\{\overline v_{k,t},0\},
            V_{\max}
        \}
    }{
        V_{\max}
    }
    \label{eq:common-variability-normalization}
\end{equation}
The specific values of the EWMA coefficient $\beta_v$ and the normalization
scale $V_{\max}$ are provided in the implementation setting of each
experiment.

\paragraph{Scaling of policy scores for the common DPP interface.}

The DPP-controlled policies described below construct source-wise raw priority
scores in different ways.
Let $u_{k,t}^{\pi}\geq 0$ denote the raw priority score assigned by policy
$\pi$ to source $k$ at slot $t$.
To prevent differences in policy-specific raw-score magnitudes from affecting
the relative balance between the reward term and the virtual-queue price in
the common DPP controller, we apply per-slot sum normalization to the policies in the
reported policy-comparison experiments:
\begin{equation}
    \varphi_{k,t}^{\pi}
    =
    \frac{
        u_{k,t}^{\pi}
    }{
        \sum_{j=1}^{K}u_{j,t}^{\pi}
        +
        \epsilon
    }.
    \label{eq:app-common-score-normalization}
\end{equation}
Because all source scores within the same slot are divided by the same positive quantity, this normalization preserves the source-wise ranking and relative priority within each policy.
Moreover, by placing the normalized priority scores on an approximately common scale, it ensures that differences in scheduling actions across policies arise from their source-wise relative priorities rather than arbitrary differences in raw-score magnitudes.
Although the reported policy comparisons use per-slot sum normalization, the same controller interface can also accommodate fixed reference scaling, in which each raw score is divided by a precomputed reference value that is held constant throughout the rollout.
For the FSR-PS theorem-validation experiment, the fixed reference scale is constructed once before the rollout from representative values of its three score components.
This fixed-scaling scheme is used in the synthetic diagnostics that validate Theorem~\ref{thm:degradation}, Theorem~\ref{thm:plugin}, and Corollary~\ref{cor:degredation}.
It preserves a common score scale across slots and, where needed, allows the evaluated quantities to be converted back to the corresponding raw units.

The resulting scaled scores, together with the current transmission-success probabilities, are provided to the common DPP controller.
The action of policy $\pi$ is determined as
\begin{equation}
    \mathbf q_t^\pi
    \in
    \argmax_{\mathbf q\in\mathcal Q_t}
    \left\{
        V
        \sum_{k=1}^{K}
        q_kp_{k,t}\varphi_{k,t}^{\pi}
        -
        Z_t\mathbf c_t^\top\mathbf q
    \right\}
    \label{eq:app-common-dpp-action}
\end{equation}
Random, RR, Max-Age, and Max-Age/cost are cardinality-based policies that do not use source-wise raw priority scores as reward inputs to the common DPP controller; therefore, the above score-scaling procedure is not applied to them.

\subsection{Scheduling Policies and Baselines}
\label{app:baselines}
In this experiment, we compare the proposed Factorized Stale-Risk Plug-in Scheduler (\textbf{FSR-PS}) with cardinality-based policies, single-factor ablation policies, a Whittle-index-based AoI policy, and an online contextual-bandit policy.
These policies are designed to differ in both the information used to assess the value of refreshing each feature and the manner in which that information is converted into a source-wise score.
Except for the cardinality-based policies described below, all DPP-controlled policies use the same feasible action set, communication costs, virtual-queue-based primal--dual budget controller, and per-slot optimization procedure as \textbf{FSR-PS}.
Accordingly, the primary distinction among the DPP-controlled policies lies in the source-wise raw priority score supplied to the controller at each slot and in the estimation or learning procedure used to construct that score.

\paragraph{Cardinality-based scheduling baselines.}

The cardinality-based baselines select exactly $m$ sources for refresh attempts in each slot.
These policies do not directly account for the long-term average communication-cost constraint and differ only in the priority rule used to select sources.
Accordingly, under each experimental condition, the same value of $m$ is applied to all cardinality-based baselines, and the long-term average communication cost actually incurred by each policy is reported together with its performance.

\textbf{Random} uniformly selects $m$ distinct sources at random from the entire source set in each slot, independently of the selections made in previous slots.

\textbf{RoundRobin (RR)} selects $m$ sources according to a fixed cyclic ordering of the source indices.
For example, when $K=10$ and $m=3$, the selected sets repeat in the order $\{1,2,3\}$, $\{4,5,6\}$, $\{7,8,9\}$, and $\{10,1,2\}$.
Thus, like Random, RR selects $m$ sources in each slot, but instead of selecting them randomly, it ensures that all sources receive refresh attempts sequentially.

Although these cardinality-based policies select the same number of sources, the communication costs of their selected sources can differ, and hence their realized long-term average costs may also differ across policies.
They should therefore be interpreted separately from DPP-controlled policies, which are explicitly designed to satisfy the average-budget constraint.

\paragraph{DPP-controlled scheduling policies.}

The DPP-controlled policies use the same virtual-queue-based budget controller and per-slot optimization procedure as FSR-PS, differing only in the raw priority score used to construct the refresh value of each source.
Sens-PS, Var-PS, and Age-PS are ablation policies that respectively use only one of the three FSR-PS components: prediction sensitivity, temporal variability, and age-dependent staleness.

\textbf{Sens-PS} uses only the normalized prediction-sensitivity factor $\widehat s_k$ as its source-wise raw priority score.
It therefore reflects the relative influence of each source on the predictor output, but does not account for online temporal variability or current
staleness.

\textbf{Var-PS} uses only the normalized online temporal-variability factor $\widehat v_{k,t}$ as its source-wise raw priority score.
It therefore assigns higher priority to sources for which large measurement changes have been observed at recent successful refreshes, but does not use prediction sensitivity or current AoI as separate priority factors.

\textbf{Age-PS} uses only the normalized pre-decision AoI $\widehat a_{k,t}$ as its source-wise raw priority score.
It therefore assigns higher priority to sources that have not been successfully refreshed for a long time, but does not account for source-wise differences in prediction sensitivity or temporal variability.

\textbf{Whittle} is a DPP-controlled baseline that uses Whittle-index-based AoI urgency as its source-wise raw priority score.
First, the clipped age is defined as
\begin{equation}
    H_{k,t}
    =
    \min\{A_{k,t},A_{\max}\}
\end{equation}
The Whittle raw priority is then computed as
\begin{equation}
    g_{k,t}^{\mathrm{Whittle}}
    =
    H_{k,t}
    \left(
    \bar p H_{k,t}
    +
    2-\bar p
    \right)
    \label{eq:whittle-raw-score}
\end{equation}
where $\bar p$ denotes the reference channel-success probability used in the Whittle-index calculation.
Under the common evaluation setting of this paper, the long-term average transmission-success probability of each source is $\bar p=0.5$; hence,
\begin{equation}
    g_{k,t}^{\mathrm{Whittle}}
    =
    H_{k,t}
    \left(
    0.5H_{k,t}+1.5
    \right)
\end{equation}
Accordingly, the Whittle priority increases quadratically with AoI and assigns higher urgency to sources that have not been successfully refreshed for a long time.
The Whittle score itself does not use predictor-derived sensitivity or online temporal variability.

\textbf{LinUCB} is a contextual-bandit baseline that online learns source-wise refresh values from the pre-decision context.
For the nonlinear analytic-oracle diagnostic, it uses a context consisting of normalized sensitivity, age-dependent staleness, online variability, and their interactions:
\begin{equation}
    \mathbf z_{k,t}^{\mathrm{NL}}
    =
    \left[
    1,\;
    \widehat s_k,\;
    \widehat a_{k,t},\;
    \widehat v_{k,t},\;
    \widehat s_k\widehat v_{k,t},\;
    \widehat v_{k,t}\widehat a_{k,t},\;
    \widehat s_k\widehat v_{k,t}\widehat a_{k,t}
    \right]^{\top}.
\end{equation}
For the real distributed sensing benchmark, the context includes the source identity and the current cache state:
\begin{equation}
    \mathbf z_{k,t}^{\mathrm{real}}
    =
    \left[
    1,\;
    \mathbf e_k^{\top},\;
    \widehat s_k,\;
    \widehat a_{k,t},\;
    \widehat v_{k,t},\;
    \widetilde x_{k,t}
    \right]^{\top}.
\end{equation}
Here, the first scalar $1$ is an intercept, and $\mathbf e_k$ denotes the one-hot identity vector of source $k$.
Finally, $\widetilde{x}_{k,t}$ is the most recently successfully received cached measurement of source $k$ available to the scheduler immediately before the decision at slot $t$, represented on the same normalized scale as the predictor input.
The optimistic update value produced by LinUCB is clipped at $0$ and used as a nonnegative raw priority score.
After each successful reception, LinUCB updates its ridge regression model using the source’s pre-decision context and the change in predictor output obtained by replacing only that source’s cached value with its received value.
Failed or unselected requests provide no update, and the learning reward uses neither unreceived feature values nor prediction targets.
In the nonlinear synthetic diagnostic, the reward is the squared Euclidean norm of the change in the learned predictor’s output. In CHL, the reward is $d/(0.01+d)$, where $d$ is the absolute change in the soft-sensor output.
The exploration coefficient was selected separately for each environment. We used $3.0$ in the synthetic diagnostic and selected $0.5$ from $\{0.25,0.5,1.0\}$ for CHL.
The ridge coefficient was fixed at $1$ in both environments.

\textbf{FSR-PS} is the proposed policy that constructs source-wise raw stale-risk scores by combining predictor-derived prediction sensitivity, an online temporal-variability estimate, and current staleness.
FSR-PS constructs refresh priorities using the learned predictor and pre-decision information. In the main synthetic experiments, it also uses the ground-truth AR(1) coefficient $\rho$.
The specific methods for estimating and combining prediction sensitivity, temporal variability, and staleness are defined separately in the implementation setting of each experiment.

\subsection{Common Retrospective Priority-Alignment Metrics}
\label{app:alignment-metrics}

\paragraph{Captured Error Reduction (CER).}

CER evaluates how well the source-wise raw priority ranking formed by policy $\pi$ at the pre-decision state of slot $t$ identifies prediction-relevant refresh opportunities.
Here, $\sigma_{t}^{\pi}(1),\ldots,\sigma_{t}^{\pi}(K)$ denote the source ordering in descending order of the nonnegative raw priority scores formed by policy $\pi$ immediately before they are passed to the common controller.
Accordingly, CER evaluates score-level priority quality rather than the final scheduling action, which additionally reflects channel reliability, communication cost, virtual-queue price, and the feasible action set.
For the ranking-based priority-alignment metrics in this section, we use the common cutoff $\kappa_{\mathrm{align}}=3$.

For each policy $\pi$, slot $t$, and source $k$, we define the experiment-specific reference relevance as follows:
\begin{equation}
    r_{k,t}^{\pi}
    =
    \begin{cases}
    g_{k,t}^{\mathrm{Ref}},
    &
    \text{for the nonlinear synthetic experiment},\\
    h_{k,t}^{\pi},
    &
    \text{for the real distributed sensing benchmark}.
    \end{cases}
    \label{eq:common_reference_relevance}
\end{equation}
For CER in the nonlinear synthetic experiment, we generate a common trajectory by requesting two sources per slot in round-robin order and updating the cache after successful receptions.
At each slot, all policies rank the sources using the same pre-decision cache values and feature ages. We compute the analytic reference stale-risk scores $g_{k,t}^{\mathrm{Ref}}$ on that same state.
Discrepancy, communication cost, and AoI dispersion are computed on each policy's own rollout.
For the real distributed sensing benchmark, $h_{k,t}^{\pi}$ denotes the positive retrospective marginal gap reduction.

The top-$\kappa_{\mathrm{align}}$ set of the policy ranking and the corresponding reference-optimal set are respectively defined as
\begin{equation}
    \mathcal{P}_{t}^{\pi}
    =
    \left\{
    \sigma_{t}^{\pi}(j)
    \right\}_{j=1}^{\kappa_{\mathrm{align}}},
    \qquad
    \mathcal{O}_{t}^{\pi}
    =
    \operatorname{Top}_{\kappa_{\mathrm{align}}}
    \left(
    \mathbf r_{t}^{\pi}
    \right)
    \label{eq:common_alignment_sets}
\end{equation}
CER is a gain-weighted capture ratio that normalizes the reference relevance captured by the policy top set by that captured by the ideal top set:
\begin{equation}
    \mathrm{CER}_{t}^{\pi}
    =
    \frac{
    \sum_{k\in\mathcal{P}_{t}^{\pi}} r_{k,t}^{\pi}
    }{
    \sum_{k\in\mathcal{O}_{t}^{\pi}} r_{k,t}^{\pi}
    +
    \epsilon
    }.
    \label{eq:common_cer}
\end{equation}
The reported value is computed as the slot-wise average over the evaluation horizon $T$:
\begin{equation}
    \mathrm{CER}^{\pi}
    =
    \frac{1}{T}
    \sum_{t=1}^{T}
    \mathrm{CER}_{t}^{\pi}.
\end{equation}
A CER value closer to $1$ indicates that the policy's raw priority ranking effectively captures sources with high reference relevance at the corresponding pre-decision state.

Random and RR do not generate intrinsic source-wise priority scores.
Therefore, for the ranking-based diagnostics of these cardinality-based policies, we use the realized refresh-request indicator $q_{k,t}^{\pi}$ as a binary diagnostic priority value.
That is, requested sources are ranked ahead of non-requested sources, and ties within the same binary value are resolved using a deterministic tie-breaking rule fixed commonly across all policies.
In contrast, for score-based policies, $\sigma_{\pi,t}$ is constructed from the raw priority scores passed by the policy to the common controller.

\subsection{Stale-Input Prediction Discrepancy}

For policy $\pi$, let $\mathbf{x}_t$ denote the fully fresh input at slot $t$, and let $\widetilde{\mathbf{x}}_{t}^{\pi,+}$ denote the post-refresh cached input that reflects the current-slot refresh outcome.
Letting $f_{\mathrm{eval}}$ denote the evaluation predictor for each experiment, the reporting discrepancy at slot $t$ is
\begin{equation}
    \delta_t^\pi
    =
    \left\|
    f_{\mathrm{eval}}(\mathbf{x}_t)
    -
    f_{\mathrm{eval}}
    \left(
    \widetilde{\mathbf{x}}_{t}^{\pi,+}
    \right)
    \right\|_2^{\rho_{\mathrm{disc}}}
    \label{eq:app-instantaneous-prediction-discrepancy}
\end{equation}
In the synthetic experiment, $(f_{\mathrm{eval}},\rho_{\mathrm{disc}})=(f^\star,2)$, whereas in the real-data experiment, $(f_{\mathrm{eval}},\rho_{\mathrm{disc}})=(f,1)$.
Accordingly, the nonlinear synthetic environment uses the squared $L_2$ discrepancy between vector-valued outputs, whereas the scalar-output real-data experiment reduces to
\begin{equation}
    \delta_t^\pi
    =
    \left|
    f(\mathbf{x}_t)
    -
    f\left(\widetilde{\mathbf{x}}_{t}^{\pi,+}\right)
    \right|
\end{equation}

The normalized stale-input prediction discrepancy reported over the evaluation horizon $T$ is defined as
\begin{equation}
    D^\pi
    =
    \frac{
    \displaystyle
    \sum_{t=1}^{T}
    \left\|
    f_{\mathrm{eval}}(\mathbf{x}_t)
    -
    f_{\mathrm{eval}}
    \left(
    \widetilde{\mathbf{x}}_{t}^{\pi,+}
    \right)
    \right\|_2^{\rho_{\mathrm{disc}}}
    }{
    \displaystyle
    \sum_{t=1}^{T}
    \left\|
    f_{\mathrm{eval}}(\mathbf{x}_t)
    \right\|_2^{\rho_{\mathrm{disc}}}
    }
    \label{eq:app-normalized-prediction-discrepancy}
\end{equation}
This quantity normalizes the cumulative prediction discrepancy induced by cached inputs by the cumulative magnitude of the fully fresh prediction outputs.
In tables and figures, we report $100D^\pi$ as the percentage $(\%)$ of the normalized stale-input prediction discrepancy.

\section{Additional Synthetic Diagnostics}
\label{app:synthetic}

This section presents three additional synthetic experiments that complement the theoretical analysis.
The Controlled Stale-Risk Perturbation Validation examines whether controlled score errors produce the reward-gap behavior predicted by Theorem~\ref{thm:plugin} and how they affect refresh decisions.
The Linear Random-Walk Stale-Risk Validation verifies that, in the linear special case of Theorem~\ref{thm:degradation}, the analytic residual stale risk equals the conditional mean of the realized stale-input discrepancy.
The Nonlinear Plug-in Guarantee and Budget-Control Validation examines whether the empirical counterparts of the bounds in
Theorem~\ref{thm:plugin} and Corollary~\ref{cor:degredation} remain satisfied in a nonlinear closed-loop environment and evaluates the performance--queue trade-off and budget adaptation of FSR-PS.
We first describe the simulation and evaluation settings used in the relevant synthetic experiments.
The environment, score construction, and evaluation specific to each experiment are then presented in the corresponding subsections.

\subsection{Synthetic Experimental Setup}
\label{app:synthetic-setup}

This subsection describes the simulation and evaluation components used in one or more of the synthetic experiments.
We first specify the common rollout protocol and the use of shared exogenous realizations across policies.
We then introduce the additional reference policies used only in the synthetic evaluations.
Finally, we define the trajectory-conditioned reward diagnostics and action-level agreement metrics used in the controlled perturbation experiments.
The predictor, feature dynamics, channel model, and stale-risk score specific to each environment are defined separately in the corresponding experimental subsection.

\paragraph{Synthetic simulation protocol.}

The synthetic experiments in this section follow the same basic simulation and evaluation protocol.
Each source $k$ is assigned a time-invariant heterogeneous communication cost according to
\begin{equation}
    c_k
    \sim
    \operatorname{Unif}(0.3,1.6),
\end{equation}
and the sampled cost remains fixed throughout the entire horizon of the corresponding environment.
Unless explicitly varied in a separate parameter-sensitivity experiment, the prescribed average budget and the primal--dual control parameter are set to
\begin{equation}
    \eta=3,
    \qquad
    V=100,
\end{equation}
respectively.

The transmission-success probability is configured differently depending on the objective of each experiment.
In the Controlled Stale-Risk Perturbation Validation, it is fixed for all sources and slots as
\begin{equation}
    p_{k,t}=0.5
\end{equation}
to isolate the effect of score perturbations.
The linear random-walk and nonlinear experiments use the time-varying transmission-success probabilities defined in their respective environments.

Under the same experimental setting, the source costs, feature-process realizations, channel-reliability traces, and Bernoulli transmission-success randomness are shared across all policies being compared.
Therefore, performance differences among the policies arise not from differences in the exogenous environment, but from their refresh decisions and the resulting cache, AoI, virtual-queue, and priority-score trajectories.
To reduce dependence on a particular random realization, each setting is repeated over $10$ distinct rollout seeds, and all synthetic results are reported as the mean of the seed-level metrics.

\paragraph{Synthetic benchmark policies.}
In addition to the policies defined in the common evaluation protocol, the synthetic experiments include Max-Age, Max-Age/cost, and Oracle-PS as additional comparison policies.

\textbf{Max-Age} is an AoI-based cardinality policy that prioritizes sources that have remained stale for the longest time.
At slot $t$, it sorts the current AoIs $A_{k,t}$ in descending order and selects the $m$ sources with the largest AoIs as refresh-attempt targets.

\textbf{Max-Age/cost} extends \textbf{Max-Age} by accounting for heterogeneous communication costs.
It assigns source $k$ the priority $A_{k,t}/c_k$ and selects the $m$ sources with the largest priorities, thereby favoring sources with large AoIs and relatively low communication costs.
Although Max-Age and Max-Age/cost select the same number of sources per slot, their realized average communication costs may differ because they can select sources with different costs.

\textbf{Oracle-PS} computes analytic stale-risk scores using the ground-truth predictor and source dynamics available in the synthetic environments.
It is not intended for practical implementation, but serves as an analytic reference for evaluating how closely FSR-PS and the other non-oracle policies approximate the ideal source-priority structure.
Its analytic score is defined separately for each applicable synthetic environment.

\paragraph{Trajectory-conditioned evaluation for controlled perturbations.}

In the Controlled Stale-Risk Perturbation Validation and the controlled perturbation experiment in the nonlinear environment, the ideal score $g_{k,t}$ and the perturbed plug-in score $\widehat g_{k,t}$ defined for each environment are evaluated using the same trajectory-conditioned procedure.
The specific construction of each score and the corresponding perturbation mechanism are defined separately in the respective experiments.

The evaluation is performed along the pre-decision trajectory actually induced by the plug-in policy.
Specifically, the cache, AoI, channel state, communication cost, and virtual-queue state generated by the policy are held fixed, and the feasible counterfactual refresh actions at each slot are then evaluated.
Accordingly, no separate cache, AoI, or queue trajectory is generated to compute the priced trajectory-conditioned benchmark.

Along the policy-induced trajectory, the empirical uniform plug-in reward error is computed as
\begin{equation}
\widehat{\Delta}_T
=
\frac{1}{T}
\sum_{t=1}^{T}
\sup_{\boldsymbol q\in\mathcal{Q}_t}
\left|
\sum_{k=1}^{K}
q_k p_{k,t}
\left(
g_{k,t}-\widehat g_{k,t}
\right)
\right|
\label{eq:empirical-uniform-plugin-error}
\end{equation}
This quantity is not the score difference associated with the specific action actually executed. Rather, it is the time average of the maximum reward error that can arise over the entire feasible action set at each slot.

For an arbitrary trajectory-conditioned action rule $\alpha$, the empirical queue-price term is defined as
\begin{equation}
\widehat{\Gamma}_T(\alpha)
=
\frac{1}{VT}
\sum_{t=1}^{T}
Z_t
\left(
\boldsymbol c^\top
\boldsymbol q_t^\alpha
-
\eta
\right)
\label{eq:empirical-queue-price-term}
\end{equation}
Here, $\boldsymbol q_t^\alpha$ denotes the counterfactual refresh action selected by action rule $\alpha$ at the policy-induced pre-decision state.

The empirical gap between the priced trajectory-conditioned benchmark and the plug-in policy's average ideal stale-risk reduction reward is defined as
\begin{equation}
\widehat d_T
=
\widehat r_{T,\mathrm{tc}}^\star
-
\widehat r_{T,\mathrm{alg}}^{\mathrm{ideal}}
\label{eq:empirical-priced-reward-gap}
\end{equation}

\paragraph{Action-level agreement under controlled perturbation.}

To examine whether plug-in score perturbations affect not only the reward-level gap but also the actual refresh decisions, we compare the action sets selected by the plug-in primal--dual policy and the priced trajectory-conditioned benchmark.
For the same synthetic state, channel realization, and price, let $\mathcal{S}^{\mathrm{alg}}_t$ and $\mathcal{S}^{\mathrm{tc}}_t$ denote the refresh-request sets selected by the two policies at slot $t$, respectively.
The agreement between the two action sets is measured using the Jaccard similarity and the exact action-match indicator as follows:
\begin{equation}
    J_t
    =
    \frac{
    \left|
    \mathcal{S}^{\mathrm{alg}}_t
    \cap
    \mathcal{S}^{\mathrm{tc}}_t
    \right|
    }{
    \left|
    \mathcal{S}^{\mathrm{alg}}_t
    \cup
    \mathcal{S}^{\mathrm{tc}}_t
    \right|
    },
    \qquad
    M_t
    =
    \mathbf{1}
    \left\{
    \mathcal{S}^{\mathrm{alg}}_t
    =
    \mathcal{S}^{\mathrm{tc}}_t
    \right\}
\end{equation}
When both refresh-request sets are empty, we define $J_t=1$.
Here, $J_t$ represents the proportion of features commonly selected by the two policies, and $M_t$ takes the value of $1$ only when the two refresh-request sets are exactly identical.
Both metrics are reported as slot-wise averages over the entire evaluation period.

\subsection{Controlled Stale-Risk Perturbation Validation}
\label{app:controlled-plugin}

In this diagnostic, the source-specific sensitivity and variability coefficients are independently generated according to
\begin{equation}
s_k\sim\mathcal{N}(0,0.15^2),
\qquad
v_k\sim\operatorname{Unif}(0.01,0.09),
\label{eq:controlled-score-parameters}
\end{equation}
and the ideal stale-risk score is constructed using the current AoI as
\begin{equation}
g_{k,t}
=
s_k^2 v_k A_{k,t}.
\end{equation}
For each source and slot, $z_{k,t}\sim\mathcal{N}(0,1)$ is independently generated, and the perturbation scale is varied over
\begin{equation}
    \begin{aligned}
        \sigma \in \{
        &0,10^{-3},2{\times}10^{-3},5{\times}10^{-3},
        10^{-2},2{\times}10^{-2}, \\
        &3{\times}10^{-2},5{\times}10^{-2},
        10^{-1},2{\times}10^{-1},5{\times}10^{-1}
        \}
    \end{aligned}
    \label{eq:controlled-perturbation-scale}
\end{equation}
For each $\sigma$, the perturbed plug-in score is constructed as
\begin{equation}
\widehat g_{k,t}^{(\sigma)}
=
\operatorname{clip}
\left(
g_{k,t}+\sigma z_{k,t},
0,
G_{\max}
\right).
\label{eq:noise_score}
\end{equation}
Using this construction, we evaluate the empirical uniform plug-in reward error and the priced trajectory-conditioned reward gap~\eqref{eq:empirical-priced-reward-gap} as functions of the perturbation scale, and verify whether the reward-gap bound in Theorem~\ref{thm:plugin} is satisfied over finite-horizon trajectories.

\paragraph{Controlled score perturbation and reward-gap validation.}
\begin{figure}[!t]
    \centering
    \includegraphics[width=\columnwidth]
    {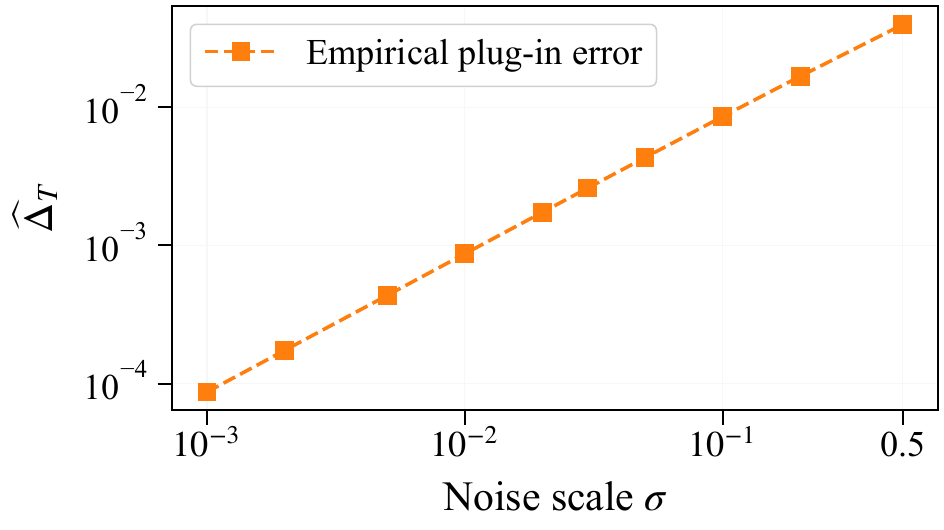}
    \caption{
        Empirical plug-in error under controlled score perturbations.
    }
    \label{fig:plugin-error}
\end{figure}

Fig.~\ref{fig:plugin-error} shows how the empirical uniform plug-in reward error $\widehat{\Delta}_T$ varies with the perturbation scale $\sigma$.
We set $G_{\max}=100$ on the fixed reference scale, and all unperturbed scores at $\sigma=0$ fell below this threshold, yielding $\widehat{\Delta}_T=0$.
As $\sigma$ increased, $\widehat{\Delta}_T$ also increased.
This demonstrates that the injected source-wise score perturbations propagate into reward differences over the feasible action set at each slot.
Here, $\widehat{\Delta}_T$ is not the average score difference observed for the executed actions, but a uniform reward-error quantity computed over the feasible refresh actions at each slot along the policy-induced pre-decision trajectory.
Therefore, it directly corresponds to the plug-in error term appearing in the reward-gap bound of Theorem~\ref{thm:plugin}.

\begin{figure}[!t]
    \centering
    \includegraphics[width=\columnwidth]{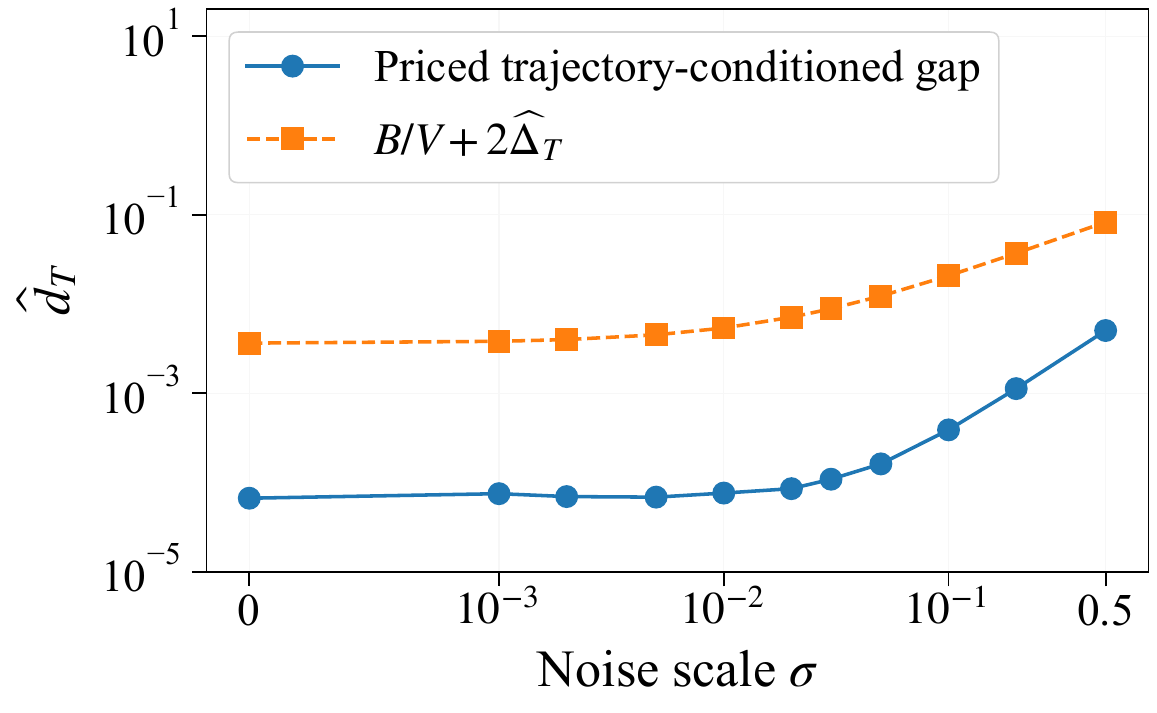}
    \caption{
    Empirical priced trajectory-conditioned reward gap and its corresponding theoretical upper bound.
    }
    \label{fig:plugin-bound}
\end{figure}

Fig.~\ref{fig:plugin-bound} shows $\widehat d_T$ and its corresponding empirical upper bound under different levels of score perturbation.
As the perturbation scale increases, $\widehat d_T$ also increases overall, but remains below $B_{\mathrm{drift}}/V+2\widehat{\Delta}_T$ in all experimental settings.
Here, $B_{\mathrm{drift}}=s_{\mathrm{ref}}B$, where $B$ is defined in Eq.~\eqref{eq:drift-constant} of the main text and $s_{\mathrm{ref}}$ is the fixed reference scale used to convert the bound to raw reward units.
In the synthetic diagnostic figures, the legend uses $B/V$ as shorthand for the raw-scale term $B_{\mathrm{drift}}/V$.
The term $B_{\mathrm{drift}}/V$ arises from primal--dual budget control, while $2\widehat{\Delta}_T$ accounts for the reward error due to score perturbation.
This result is consistent, over finite-horizon closed-loop trajectories, with the decomposition structure in Theorem~\ref{thm:plugin}, in which the plug-in score error enters the reward-gap bound as a separate reward-error term.

\begin{table*}[!t]
    \centering
    {\small
    \setlength{\tabcolsep}{3.0pt}
    \begin{tabular}{l*{11}{c}}
    \toprule
    Metric
    & $\sigma=0$
    & $10^{-3}$
    & $2{\times}10^{-3}$
    & $5{\times}10^{-3}$
    & $10^{-2}$
    & $2{\times}10^{-2}$
    & $3{\times}10^{-2}$
    & $5{\times}10^{-2}$
    & $10^{-1}$
    & $2{\times}10^{-1}$
    & $5{\times}10^{-1}$ \\
    \midrule
    Average Jaccard similarity
    & 0.9942 & 0.9937 & 0.9918 & 0.9834 & 0.9685
    & 0.9402 & 0.9139 & 0.8704 & 0.7850 & 0.6687 & 0.4634 \\
    
    Average exact action-match rate
    & 0.9817 & 0.9810 & 0.9754 & 0.9509 & 0.9088
    & 0.8329 & 0.7655 & 0.6625 & 0.4973 & 0.3272 & 0.1444 \\
    \bottomrule
    \end{tabular}
    }
    \caption{ Action-level agreement between the plug-in policy and the priced trajectory-conditioned benchmark under controlled score perturbations.}
    \label{tab:plugin_benchmark_action_agreement}
\end{table*}

\paragraph{Action-level agreement.}
Table~\ref{tab:plugin_benchmark_action_agreement} reports the average Jaccard similarity and exact action-match rate between the plug-in policy and the priced benchmark.
When $\sigma=0$, the two policies use identical scores, resulting in very high values for both action-agreement metrics.
As the perturbation scale increases, however, both metrics gradually decrease.
The fact that the exact action-match rate decreases more rapidly than the Jaccard similarity indicates that, even when the entire selected feature sets no longer coincide, the two policies may continue to share some of the most important features.

These action-level results show that Theorem~\ref{thm:plugin} does not guarantee exact action agreement between the two policies; rather, it controls the resulting reward gap.
When candidate actions have similar objective values, even a small score perturbation can change the selected action, but the associated reward-level error is quantified by $\widehat{\Delta}_T$.
Overall, controlled score perturbations increase the uniform plug-in reward error and reduce action agreement, while the resulting empirical reward gap remains within the upper bound of Theorem~\ref{thm:plugin}.

\subsection{Linear Random-Walk Stale-Risk Validation}
\label{app:linear-stale-risk}

The preceding subsection used controlled plug-in perturbations to examine how score-estimation error is converted into a plug-in reward-error term and ultimately incorporated into the reward-gap bound.
In this subsection, we consider the linear random-walk special case presented in Theorem~\ref{thm:degradation}:
\begin{equation}
    f(\mathbf{x})=\mathbf{w}^\top\mathbf{x},
    \qquad
    x_{k,t+1}
    =
    x_{k,t}
    +
    \sigma_k z_{k,t},
\end{equation}
where $z_{k,t}$ is a zero-mean, unit-variance innovation that is independent across sources and slots.
Using the same parameter distributions as in \eqref{eq:controlled-score-parameters}, with $w_k$ replacing $s_k$, we sample the linear weights and innovation variances and keep them fixed throughout the rollout.
For each source, the time-varying success probabilities are generated in complementary pairs $p_{k,t}$ and $1-p_{k,t}$ and shuffled over time, yielding an exact temporal mean of $0.5$.
In this environment, we verify whether the analytic residual stale risk exactly matches the conditional expectation of the actual stale-input prediction discrepancy.
The purpose of this diagnostic is not to reevaluate the robustness of the plug-in score, but to confirm that, in the special case consisting of a linear predictor and coordinate-wise independent random-walk dynamics, the stale-risk quantity serves as the exact conditional residual-risk quantity rather than merely as a surrogate or an upper bound.

\paragraph{Exact conditional residual stale risk.}
Specifically, let $e_{k,t}$ denote the stale residual of feature $k$ immediately before the decision at slot $t$.
In this setting, $e_{k,t}$ is given by the accumulation of the random-walk increments since the last successful refresh.
Therefore, conditioned on the decision-time information $\mathcal{F}_t$, the residuals of different coordinates have zero conditional cross moments, and the following holds for each coordinate:
\begin{equation}
\label{eq:linear-residual-second-moment}
\mathbb{E}
\left[
e_{k,t}^{2}
\mid
\mathcal{F}_t
\right]
=
v_k A_{k,t},
\end{equation}
where $v_k$ is the variance of the random-walk increments for feature $k$, and $A_{k,t}$ denotes the Age of Information (AoI) immediately before the decision at slot $t$.

Let $q_{k,t}\in\{0,1\}$ denote the scheduling action at slot $t$, and let $\xi_{k,t}\in\{0,1\}$ denote the channel success indicator.
If the refresh is successful, the post-decision residual of the corresponding feature becomes zero. Hence, the post-decision residual can be expressed as follows:
\begin{equation}
\label{eq:linear-post-decision-residual}
e_{k,t}^{+}
=
\left(
1-q_{k,t}\xi_{k,t}
\right)
e_{k,t}.
\end{equation}
Additionally, the conditional channel-success probability is given by $\mathbb{E}[\xi_{k,t}\mid\mathcal{F}_t,q_t]=p_{k,t}$.

The per-slot squared stale-input prediction discrepancy of the linear predictor is defined as follows:
\begin{equation}
\label{eq:linear-stale-discrepancy}
\ell_t
=
\frac{1}{2}\left(
\sum_{k=1}^{K}
w_k e_{k,t}^{+}
\right)^2.
\end{equation}
By coordinate independence and the zero-mean property, the cross terms between coordinates vanish under conditional expectation.
Moreover, the probability that feature $k$ is either not refreshed or its refresh attempt fails is $1-q_{k,t}p_{k,t}$.
Therefore, the following conditional-expectation equality holds for the per-slot squared stale-input prediction discrepancy:
\begin{equation}
\label{eq:linear-exact-stale-risk}
\mathbb{E}
\left[
\ell_t
\mid
\mathcal{F}_t,q_t
\right]
=
\frac{1}{2}
\sum_{k=1}^{K}
\left(
1-q_{k,t}p_{k,t}
\right)
w_k^2 v_k A_{k,t}.
\end{equation}
Importantly, this equality remains valid even when the scheduling action is selected by a closed-loop policy that depends only on the history $\mathcal{F}_t$ available up to the current time.
That is, even for an adaptive policy such as FSR-PS, which selects actions based on the current AoI, channel reliability, and virtual queue, equation~\eqref{eq:linear-exact-stale-risk} continues to hold as long as the policy does not use future random-walk innovations or channel outcomes.

\paragraph{Empirical validation.}

\begin{table*}[!t]
    \centering
    {\small
    \setlength{\tabcolsep}{2.4pt}
    \begin{tabular}{l*{10}{c}}
        \toprule
        Metric
        & $\eta=1$
        & $\eta=2$
        & $\eta=3$
        & $\eta=4$
        & $\eta=5$
        & $\eta=6$
        & $\eta=7$
        & $\eta=8$
        & $\eta=9$
        & $\eta=10$ \\
        \midrule
        Empirical squared stale-input prediction discrepancy
        & 0.2770
        & 0.1342
        & 0.0930
        & 0.0678
        & 0.0548
        & 0.0468
        & 0.0398
        & 0.0352
        & 0.0320
        & 0.0298 \\
        
        Analytic raw residual stale risk
        & 0.2698
        & 0.1374
        & 0.0922
        & 0.0688
        & 0.0554
        & 0.0464
        & 0.0402
        & 0.0356
        & 0.0322
        & 0.0298 \\
        \bottomrule
    \end{tabular}
    }
    \caption{FSR-PS results in the linear random-walk diagnostic: empirical squared discrepancy and analytic residual stale risk.}
    \label{tab:linear-rw-stale-risk}
\end{table*}

Table~\ref{tab:linear-rw-stale-risk} compares the empirical squared stale-input prediction discrepancy induced by FSR-PS with the analytic raw residual stale risk under each prescribed average budget $\eta$.
To assess the identity in \eqref{eq:linear-exact-stale-risk}, the two rows report the rollout averages of the observed squared discrepancy and the analytic residual stale risk, respectively.
Thus, the two metrics correspond to the realized squared discrepancy and its conditional expectation, respectively, and the difference between them reflects sampling variability arising from the finite-horizon rollout rather than structural bias in the analytic risk model.

In Table~\ref{tab:linear-rw-stale-risk}, the two metrics agree very closely across all budget levels and decrease together as $\eta$ increases.
Based on the reported values, their maximum absolute difference is $7.2\times10^{-3}$, attained at $\eta=1$, and the difference remains at most $1.0\times10^{-3}$ for $\eta\geq3$.

This common decreasing trend arises because, as the average budget increases, the scheduler can refresh features with larger expected reductions in stale residuals more frequently.
Consequently, the feature-level AoI and residual variance decrease, and the analytic risk accurately tracks the resulting reduction in the realized stale-input prediction discrepancy.
In particular, this result shows not only that the two metrics exhibit similar trends with respect to the budget, but also that the absolute risk scale predicted by~\eqref{eq:linear-exact-stale-risk} agrees with the realized discrepancy.

The small remaining difference between the two values is attributable to sampling variability in the random-walk innovations and channel-success outcomes realized over the finite-horizon rollout.
Moreover, although the coordinate cross terms arising from the expansion of the realized squared discrepancy vanish under conditional expectation, their time average over a single finite rollout need not be exactly $0$.
Therefore, this difference should be interpreted not as a structural bias that violates the conditional-expectation relation in~\eqref{eq:linear-exact-stale-risk}, but as a natural Monte Carlo fluctuation arising when a conditional expectation is compared with a single finite-horizon realization.

Therefore, these results confirm that the analytic residual stale-risk score can be constructed exactly in the linear random-walk special case.
That is, in this setting, the stale-risk term does not serve merely as a heuristic proxy for controlling the realized squared stale-input prediction discrepancy; rather, it acts as an exact residual-risk quantity that corresponds precisely to its conditional mean.

\subsection{Nonlinear Plug-in Guarantee and Budget-Control Validation}
\label{sec:nonlinear_synthetic}

In this section, we first define the nonlinear prediction environment and explain how the analytic Oracle-PS score and the learned FSR-PS score are constructed in this setting.
We then conduct two experiments.
In the first experiment, we perturb the analytic Oracle score according to~\eqref{eq:noise_score} over the noise scales specified in~\eqref{eq:controlled-perturbation-scale}, following the same procedure as in the Controlled Stale-Risk Perturbation Validation.
We then examine whether the empirical counterparts of the bounds in Theorem~\ref{thm:plugin} and Corollary~\ref{cor:degredation} remain satisfied as the noise scale varies.
In the second experiment, we vary $V$ and $\eta$ using the learned FSR-PS score and evaluate the performance--queue trade-off and average-budget adaptation in terms of prediction discrepancy, communication cost, and the virtual queue.

\paragraph{Nonlinear prediction environment.}

Let $\mathbf{x}_t=[x_{1,t},\ldots,x_{K,t}]^\top$ denote the fresh feature vector in slot $t$.
The ground-truth predictor
$f^\star:\mathbb{R}^K\rightarrow\mathbb{R}^K$ is defined as
\begin{equation}
    f^\star(\mathbf{x})
    =
    U
    \begin{bmatrix}
        \theta_1(a)\phi(x_1)\\
        \vdots\\
        \theta_K(a)\phi(x_K)
    \end{bmatrix},
    \qquad
    \phi(x)
    =
    \frac{x+\lambda\tanh(\kappa x)}
    {1+\lambda}.
\end{equation}
Here, the fixed orthogonal matrix $U$, satisfying $U^\top U=I$, mixes the transformed feature components into a vector-valued output.
Because the derivative of the nonlinear transformation $\phi$ varies with the feature value, the local prediction sensitivity of source $k$ depends on both the feature-specific weight and the current feature value, as given by
\begin{equation}
\left|
\frac{\partial f^\star(\mathbf{x})}{\partial x_k}
\right|_2^2
=
\theta_k^2(a)
\bigl[\phi'(x_k)\bigr]^2.
\end{equation}
Therefore, even for the same source, its influence on the prediction output may vary depending on the current state.

Moreover, by the orthogonality of $U$, the squared prediction discrepancy between the fresh input $\mathbf{x}$ and the cached input $\widetilde{\mathbf{x}}$ decomposes exactly as
\begin{equation}
    \left\|
    f^\star(\mathbf{x})
    -
    f^\star(\widetilde{\mathbf{x}})
    \right\|_2^2
    =
    \sum_{k=1}^{K}
    \theta_k^2(a)
    \left[
    \phi(x_k)-\phi(\widetilde{x}_k)
    \right]^2.
\end{equation}

Accordingly, the contribution of each source's staleness to the overall prediction discrepancy can be computed on a source-wise basis.
In the experiments, the nonlinear transformation parameters are fixed at $\lambda=0.65$ and $\kappa=1.25$.

\paragraph{Controlled heterogeneity.}

Feature-wise heterogeneity in prediction sensitivity, temporal variability, and channel reliability is controlled by $a$, $b$, and $\delta$, respectively.
First, let $h_k$ denote a fixed standardized sensitivity template, and define the feature-specific prediction weight as
\begin{equation}
    \theta_k(a)
    =
    \frac{\exp(a h_k)}
    {\sum_{j=1}^{K}\exp(a h_j)}.
\end{equation}
When $a=0$, all features have equal weights, whereas the differences among feature-specific weights become larger as $a$ increases.
However, the actual local prediction sensitivity depends not only on $\theta_k(a)$ but also on the state-dependent term $\phi'(x_k)$.

The stationary variance of feature $k$ is defined using a fixed standardized variability template $r_k$ as
\begin{equation}
    \tau_k^2(b)
    =
    \tau_0^2
    \frac{\exp(b r_k)}
    {\frac{1}{K}\sum_{j=1}^{K}\exp(b r_j)}.
\end{equation}
Each feature evolves according to an independent stationary Gaussian AR process:
\begin{equation}
    x_{k,t+1}
    =
    \rho x_{k,t}
    +
    \sqrt{\tau_k^2(b)(1-\rho^2)}
    \,\epsilon_{k,t+1},
    \qquad
    \epsilon_{k,t}\sim\mathcal{N}(0,1).
\end{equation}
When $b=0$, all features have the same stationary variance, whereas the differences in temporal variability across features become larger as $b$ increases.
The normalization above ensures that
\begin{equation}
    \frac{1}{K}\sum_{k=1}^{K}\tau_k^2(b)=\tau_0^2
\end{equation}
is maintained.
Thus, $b$ changes only the distribution of variability across features without altering the overall average variability.
In the experiments, the AR correlation coefficient and the baseline stationary standard deviation are fixed as
\begin{equation}
    \rho=\exp(-0.02),
    \qquad
    \tau_0=0.75.
\end{equation}

Finally, the transmission-success probability of source $k$ in slot $t$ is defined as
\begin{equation}
    p_{k,t}
    =
    \frac{1}{2}
    +
    \frac{\delta}{2}z_{k,t},
    \qquad
    z_{k,t}\in\{-1,+1\}.
\end{equation}
For each source, the two channel states are configured to occur equally often over the evaluation horizon, thereby maintaining a long-term average success probability of $0.5$.
Thus, $\delta$ controls only the difference between the favorable and unfavorable states without changing the average channel reliability.

\paragraph{Oracle-PS score.}

Oracle-PS is assumed to have knowledge of the ground-truth predictor and the AR process parameters.
Based on the source-wise exact decomposition derived above, the exact conditional contribution of each source to the prediction discrepancy can be computed in this nonlinear environment, instead of using the generic factorized upper bound in Theorem~\ref{thm:degradation}.
Given the current cached value $\widetilde x_{k,t}$ and the pre-decision AoI $A_{k,t}$, the current feature of source $k$ follows
\begin{equation}
    X_{k,t}
    \mid
    \widetilde x_{k,t},A_{k,t}
    \sim
    \mathcal{N}
    \left(
        \rho^{A_{k,t}}\widetilde x_{k,t},
        \tau_k^2(b)
        \left[
            1-\rho^{2A_{k,t}}
        \right]
    \right).
    \label{eq:conditional_feature_distribution}
\end{equation}
Accordingly, the analytic stale-risk score of source $k$ is defined as
\begin{equation}
    g_{k,t}^{\mathrm{Oracle}}
    =
    \theta_k^2(a)
    \mathbb{E}
    \left[
        \left.
        \left(
            \phi(X_{k,t})
            -
            \phi(\widetilde x_{k,t})
        \right)^2
        \right|
        \widetilde x_{k,t},
        A_{k,t}
    \right].
    \label{eq:oracle_nonlinear_score}
\end{equation}
This quantity represents the exact conditional expected contribution of source $k$'s staleness to the prediction discrepancy, given the current pre-decision cache and AoI.
The conditional expectation above is evaluated numerically using Gauss--Hermite quadrature.

Following the Common Score Processing and DPP Interface, the source-wise raw priority score of Oracle-PS is defined as
\begin{equation}
    u_{k,t}^{\mathrm{Oracle\text{-}PS}}
    =
    g_{k,t}^{\mathrm{Oracle}}.
\end{equation}
When Oracle-PS is used as a comparison policy, these scores are sum-normalized within each slot and provided to the common DPP controller.
Thus, Oracle-PS uses the source-wise relative priorities derived from the analytic stale risk, while the current transmission-success probability $p_{k,t}$ and the communication price are incorporated separately by the common DPP controller.

\paragraph{FSR-PS score instantiation.}

In the nonlinear synthetic experiment, we use the age factor
$\widehat a_{k,t}=2(1-\rho^{A_{k,t}})$ and the EWMA estimate
$\overline v_{k,t}$ from
\eqref{eq:common-variability-observation}--\eqref{eq:common-variability-ewma}
with $\beta_v=0.04$. The raw priority score is
\begin{equation}
    u_{k,t}^{\mathrm{FSR\text{-}PS}}
    = S_k\,\overline v_{k,t}\,\widehat a_{k,t}.
    \label{eq:FSR-PS_score}
\end{equation}
Here, $S_k$ is the average over the training inputs of the squared Euclidean norm of the learned predictor's $k$th Jacobian column.
In the policy-comparison and budget-control experiments, this raw score is provided to the DPP controller after applying the common per-slot sum normalization.
For the synthetic evaluation of the theoretical bounds using FSR-PS estimates, we divide the raw priority scores by the fixed reference scale $s_{\mathrm{ref}}$ and cap the resulting scores at $10^6$.

To evaluate FSR-PS when $\rho$ is unknown, we estimated a separate coefficient $\widehat{\rho}_k$ for each feature by regressing its value at time $t+1$ on its value at time $t$ using only the training inputs.
The mean absolute estimation error across the 30 features was $0.00173$.
We then replaced $\rho$ with $\widehat{\rho}_k$ in both the age factor and the online variability update, using the same learned predictor, feature traces, and channel realizations in both runs.
At $(a,b,\delta)=(1.5,1.5,0.8)$, the mean prediction discrepancy over 10 paired runs was $7.4376\%$ with the ground-truth coefficient and $7.4472\%$ with the estimated coefficients.
The corresponding mean communication costs were $2.9987$ and $2.9991$, respectively.

\paragraph{Controlled plug-in error in the nonlinear environment.}

\begin{figure}[!t]
    \centering
    \includegraphics[width=\columnwidth]{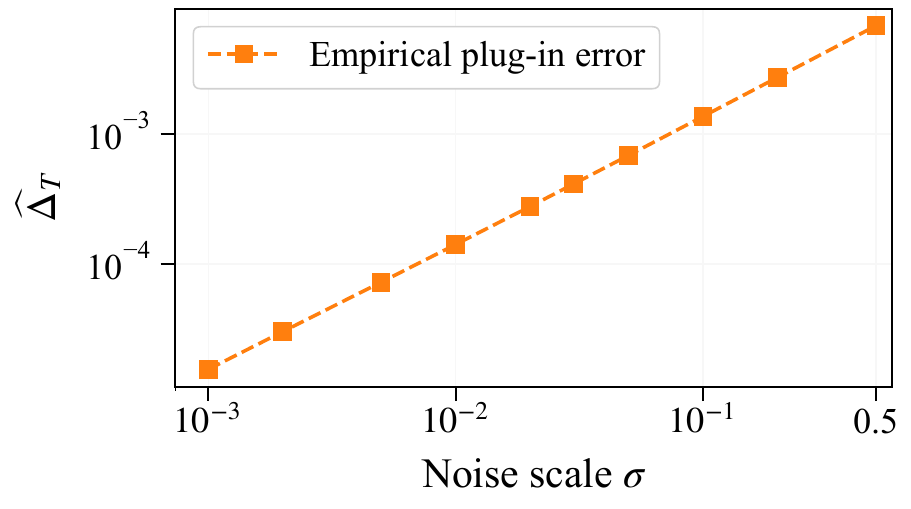}
    \caption{
    Empirical plug-in error under controlled score perturbations in the nonlinear environment.
    }
    \label{fig:nonlinear_plug_in_error}
\end{figure}
\begin{figure}[!t]
    \centering
    \includegraphics[width=\columnwidth]{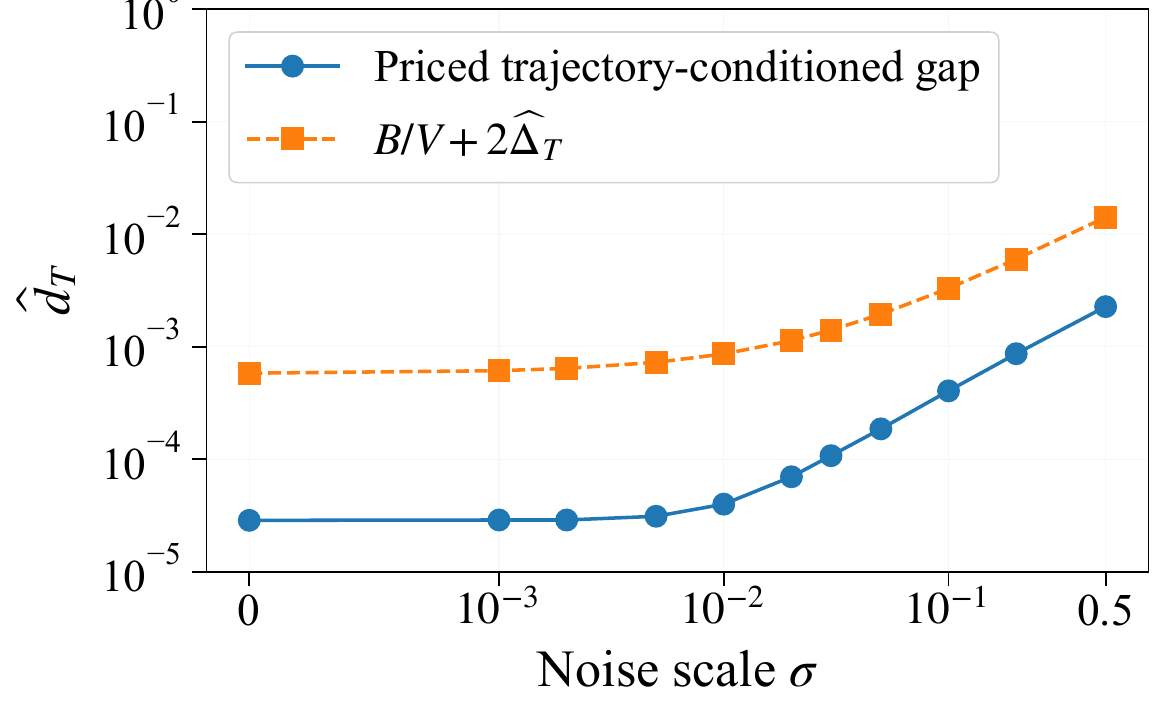}
    \caption{Empirical priced trajectory-conditioned reward gap and its Theorem~\ref{thm:plugin} upper bound under controlled score perturbations in the nonlinear environment.}
    \label{fig:nonlinear_theorem2_reward_gap_bound}
\end{figure}

Fig.~\ref{fig:nonlinear_plug_in_error} and Fig.~\ref{fig:nonlinear_theorem2_reward_gap_bound} show the empirical reward-error quantities obtained by applying controlled perturbations to the fixed-scaled analytic stale-risk score in the nonlinear environment.
Unlike the preceding score-level diagnostic, this experiment directly constructs the Oracle stale-risk score from the nonlinear prediction function and stochastic feature process.
We therefore examine whether the theoretical decomposition between the plug-in error and the resulting reward degradation continues to hold in the nonlinear closed-loop environment.

As the perturbation scale $\sigma$ increases, the empirical uniform plug-in reward error $\widehat{\Delta}_T$ increases monotonically.
Accordingly, the empirical upper bound $B_{\mathrm{drift}}/V+2\widehat{\Delta}_T$ also increases.
The empirical priced trajectory-conditioned reward gap $\widehat d_T$ likewise increases with the perturbation magnitude, but remains below the corresponding upper bound for every value of $\sigma$.
This result is consistent with the decomposition in Theorem~\ref{thm:plugin}, in which the effect of score-approximation error is captured by the additive term $2\widehat{\Delta}_T$.

\begin{figure}[!t]
    \centering
    \includegraphics[width=\columnwidth]
    {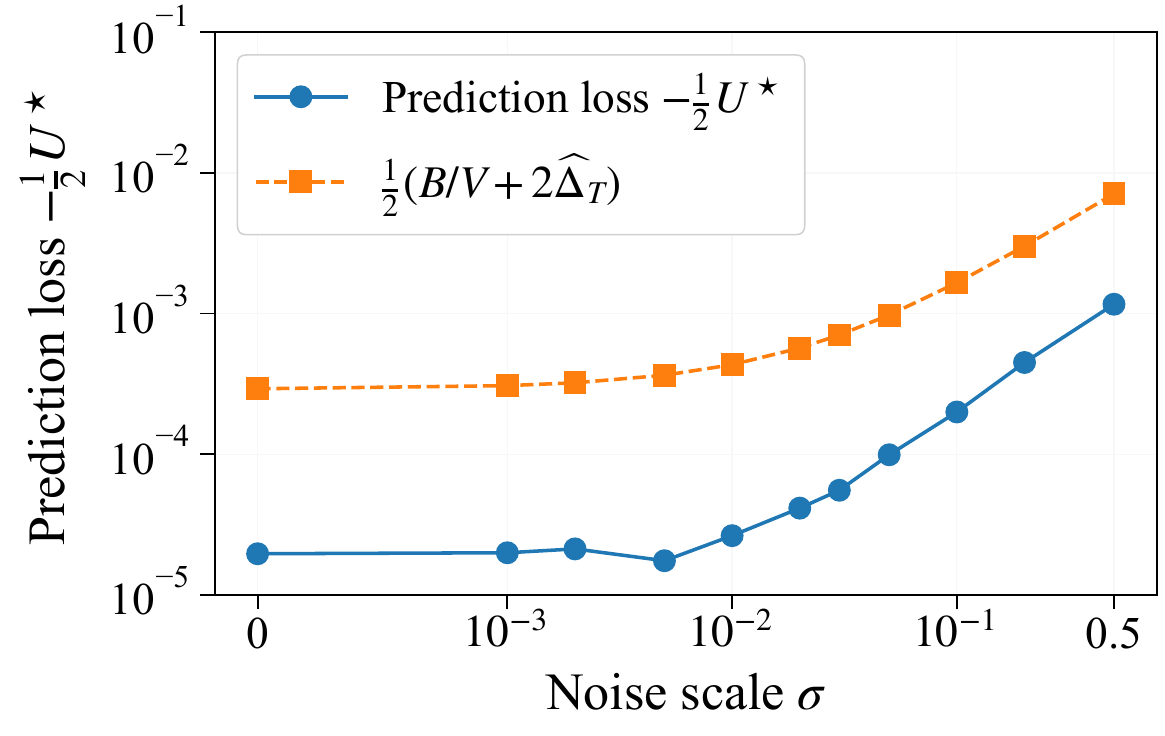}
    \caption{Empirical excess prediction loss and the corresponding Corollary~\ref{cor:degredation} upper bound under controlled score perturbations.}
    \label{fig:corollary1_loss_bound}
\end{figure}

Fig.~\ref{fig:corollary1_loss_bound} shows the empirical counterpart of Corollary~\ref{cor:degredation} under the same setting.
Specifically, it compares the excess prediction loss relative to $\frac{1}{2}U_T^\star$ with the correction term $\frac{1}{2}(B_{\mathrm{drift}}/V+2\widehat{\Delta}_T)$.
As the perturbation scale increases, both quantities increase; however, the empirical excess prediction loss remains below the corresponding correction term throughout the entire experimental range.
This result demonstrates that the effect of plug-in score error is consistently reflected in the prediction-degradation bound, even in the nonlinear closed-loop environment.

\paragraph{Validation with the FSR-PS score estimates.}

\begin{figure}[!t]
    \centering
    \includegraphics[width=\columnwidth]{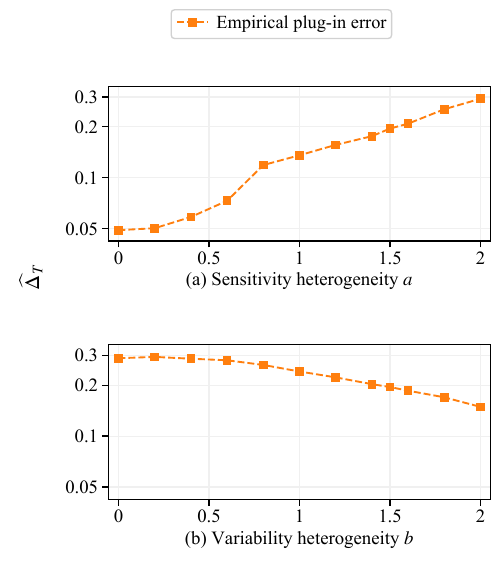}
    \caption{Empirical plug-in error of the FSR-PS score estimates under varying sensitivity and variability heterogeneity.}
    \label{fig:fsr_empirical_plugin_error}
\end{figure}

\begin{figure}[!t]
    \centering
    \includegraphics[width=\columnwidth]{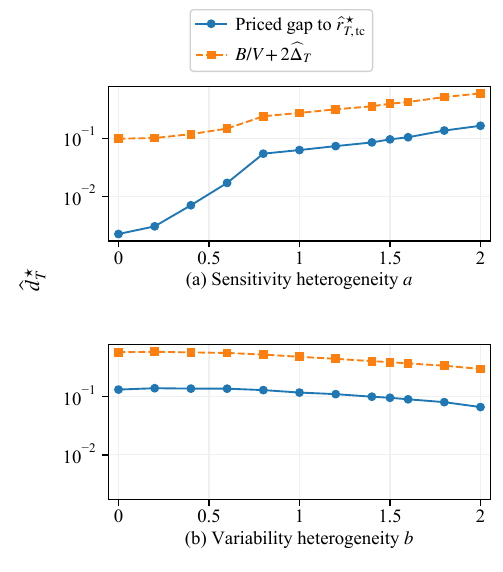}
    \caption{Empirical reward gap between the optimal priced trajectory-conditioned benchmark and FSR-PS, together with the corresponding upper bound from Theorem~\ref{thm:plugin}.}
    \label{fig:fsr_theorem2_reward_gap_bound}
\end{figure}

\begin{figure}[!t]
    \centering
    \includegraphics[width=\columnwidth]{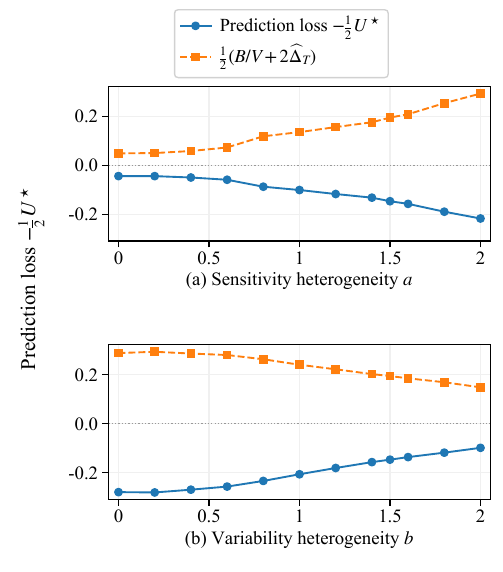}
    \caption{Empirical excess prediction loss and the corresponding Corollary~\ref{cor:degredation} upper bound using FSR-PS score estimates.}
    \label{fig:fsr_corollary1_loss_bound}
\end{figure}

We fixed $V=100$ and evaluated the FSR-PS scores $\widehat g_{k,t}$ without adding artificial perturbations.
In Figs.~\ref{fig:fsr_empirical_plugin_error}--\ref{fig:fsr_corollary1_loss_bound}, we vary sensitivity heterogeneity $a$ at fixed $b=1.5$ in panel~(a) and variability heterogeneity $b$ at fixed $a=1.5$ in panel~(b).
On each FSR-PS trajectory, we computed the ideal scores $g_{k,t}$ using a sensitivity bound for the learned predictor and the conditional mean squared gap between fresh and cached feature values under the AR(1) model.
The Gaussian AR(1) model does not impose a fixed upper limit on the ideal score $g_{k,t}$.
We therefore check whether the reward gap and prediction loss stay within their respective bounds on the simulated FSR-PS trajectories.

Fig.~\ref{fig:fsr_empirical_plugin_error} shows that the empirical plug-in reward error $\widehat{\Delta}_T$ increased with sensitivity heterogeneity $a$.
As sensitivity became more concentrated across features, the ideal scores grew more on average than the FSR-PS estimates, widening the absolute score discrepancies. 
The reward error generally decreased with variability heterogeneity $b$. 
Increasing $b$ concentrated the same total variance in fewer features. 
FSR-PS refreshed these high-variance features more frequently, while the remaining features varied less on average. 
The resulting decrease in the mean squared gap between fresh and cached values helps explain the smaller absolute reward error.

For each recorded FSR-PS trajectory, we computed $\widehat r_{T,\mathrm{tc}}^\star$ by maximizing the queue-price-adjusted mean ideal reward subject to the per-slot and horizon-average budget constraints.
Fig.~\ref{fig:fsr_theorem2_reward_gap_bound} shows that the mean priced reward gap remained well below its empirical upper bound across both sweeps, indicating that the bound was loose for the evaluated FSR-PS estimator.
At $V=100$, the drift term was small across settings, so the upper bound largely followed the empirical reward error $\widehat{\Delta}_T$ in Fig.~\ref{fig:fsr_empirical_plugin_error}, increasing with $a$ and generally decreasing with $b$.
Reducing the plug-in reward error is therefore important for obtaining a tighter bound in this setting.

Fig.~\ref{fig:fsr_corollary1_loss_bound} shows that the mean prediction loss remained below the residual-risk benchmark at every tested setting, even before the correction term from Corollary~\ref{cor:degredation} was added.
As sensitivity heterogeneity $a$ increased, the empirical reward error in Fig.~\ref{fig:fsr_empirical_plugin_error} increased and the margin between the benchmark and the observed loss widened.
As variability heterogeneity $b$ increased, the reward error generally decreased and the margin generally narrowed.
These changes in the margin primarily reflected variation in the residual-risk benchmark, while the observed mean prediction loss changed comparatively little.

\paragraph{Effect of $V$ on the reward-gap bound.}

\begin{figure}[t]
    \centering
    \includegraphics[width=\columnwidth]{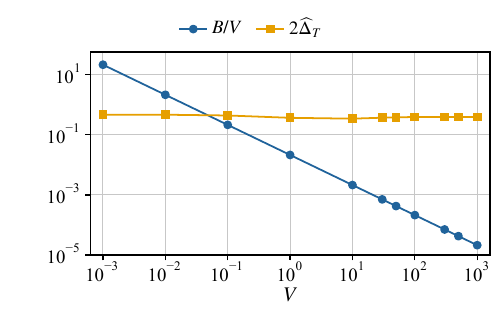}
    \caption{Comparison of the plug-in error term and the drift term as $V$ increases.}
    \label{fig:fsr_v_reward_terms}
\end{figure}

With $a=b=1.5$ and the score scale held fixed, we evaluated FSR-PS at 11 values of $V$ ranging from $0.001$ to $1000$.
Fig.~\ref{fig:fsr_v_reward_terms} shows that the drift term decreased with $V$, while the plug-in error term $2\widehat{\Delta}_T$ remained relatively stable. 
The drift term was larger at $V=0.001$ and $0.01$, and the plug-in error term was larger at every tested $V\geq 0.1$.
At large $V$, the drift term contributed little to the empirical bound, so tightening the bound depended mainly on reducing the plug-in reward error.

\paragraph{DPP control and budget sensitivity.}

According to Theorem~\ref{thm:plugin}, the finite-horizon expected average budget violation is upper-bounded as
\begin{equation}
    \left[
    \frac{1}{T}
    \sum_{t=1}^{T}
    \mathbb{E}[c_t^\top q_t]
    -
    \eta
    \right]_{+}
    \leq
    \frac{\mathbb{E}[Z_{T+1}]}{T}.
\end{equation}
Therefore, for fixed $V$, if $\mathbb{E}[Z_{T+1}]/T$ converges to $0$ as $T$ increases, the expected average budget violation also vanishes, and the long-term average-budget constraint is satisfied.
Accordingly, in this experiment, we vary $V$ and $\eta$ separately and report both the empirical average cost and $Z_{T+1}/T$ to verify whether the average-budget constraint is satisfied under each setting.

\begin{table}[!t]
    \centering
    {\small
    \setlength{\tabcolsep}{2.3pt}
    \begin{tabular}{lcccc}
        \toprule
        $V$
        & Disc.(\%)$\downarrow$
        & Cost
        & Queue
        & $Z_{T+1}/T$ \\
        \midrule
        $10^{-3}$
        & 21.0703
        & 2.4597
        & 2.8790
        & 0.0000 \\
        $10^{-2}$
        & 21.0703
        & 2.4597
        & 2.8790
        & 0.0000 \\
        $10^{-1}$
        & 21.0703
        & 2.4597
        & 2.8790
        & 0.0000 \\
        1
        & 20.6664
        & 2.4649
        & 2.8790
        & 0.0000 \\
        10
        & 8.8966
        & 2.7620
        & 2.8655
        & 0.0006 \\
        30
        & 6.1084
        & 2.9208
        & 2.7575
        & 0.0005 \\
        50
        & 5.7162
        & 2.9680
        & 2.5355
        & 0.0004 \\
        100
        & 5.4880
        & 2.9948
        & 2.7538
        & 0.0004 \\
        300
        & 5.5248
        & 3.0002
        & 5.9798
        & 0.0014 \\
        500
        & 5.5589
        & 3.0003
        & 9.4462
        & 0.0020 \\
        1000
        & 5.6174
        & 3.0004
        & 18.3811
        & 0.0040 \\
        \bottomrule
    \end{tabular}
    }
    \caption{Sensitivity of FSR-PS to the DPP control parameter $V$ under a fixed average budget.}
    \label{tab:nonlinear_v_sweep}
\end{table}

Table~\ref{tab:nonlinear_v_sweep} shows the effect of $V$ under the fixed average-budget constraint $\eta=3$.
For small $V$, the virtual-queue price has a relatively stronger influence than the stale-risk reward, causing the policy to operate conservatively and underutilize the available average budget.
As $V$ increases, the controller places greater weight on stale-risk reduction, and the empirical average communication cost approaches the prescribed budget.
The prediction discrepancy decreases substantially up to approximately $V=100$, beyond which further improvement is limited and only minor fluctuations are observed.
In contrast, the average queue remains relatively low for small and moderate values of $V$, but increases rapidly when $V$ becomes large.
The fact that $Z_{T+1}/T$ remains small across all settings indicates that the long-term average-budget constraint is empirically satisfied.
These results are consistent with the theoretical role of $V$ in controlling the trade-off between prediction performance and virtual-queue backlog.

\begin{table}[!t]
    \centering
    \small
    \setlength{\tabcolsep}{2.3pt}
    \begin{tabular}{lccccc}
        \toprule
        $\eta$
        & Disc.(\%)$\downarrow$
        & Cost
        & Queue
        & $Z_{T+1}/T$ \\
        \midrule
        0.5
        & 21.4028
        & 0.4998
        & 18.7991
        & 0.0036 \\
        1.0
        & 12.3294
        & 1.0003
        & 9.5179
        & 0.0021 \\
        1.5
        & 8.6581
        & 1.5000
        & 5.4407
        & 0.0010 \\
        2.0
        & 6.9501
        & 1.9998
        & 4.0238
        & 0.0006 \\
        2.5
        & 6.0568
        & 2.4996
        & 3.1978
        & 0.0005 \\
        3.0
        & 5.4880
        & 2.9948
        & 2.7538
        & 0.0004 \\
        3.5
        & 5.1708
        & 3.4759
        & 2.5271
        & 0.0005 \\
        4.0
        & 5.0130
        & 3.9344
        & 2.3698
        & 0.0006 \\
        \bottomrule
    \end{tabular}
    \caption{ Sensitivity of FSR-PS to the average budget constraint $\eta$ with fixed DPP control parameter $V$.}
    \label{tab:nonlinear_eta_sweep}
\end{table}

Table~\ref{tab:nonlinear_eta_sweep} shows the effect of the average budget $\eta$ for fixed $V=100$.
As $\eta$ increases, more communication resources become available, resulting in a substantial reduction in prediction discrepancy.
Across the evaluated range, the empirical average communication cost generally tracks the prescribed budget closely, while the average virtual queue decreases as the budget constraint is relaxed.
Moreover, the terminal normalized backlog $Z_{T+1}/T$ remains close to zero, confirming that the long-term average-budget constraint is empirically satisfied.
Therefore, even in a nonlinear closed-loop environment, FSR-PS adjusts communication usage according to the prescribed average budget and uses $V$ to control the balance between stale-input reduction and queue backlog.

\section{Additional Diagnostics on the Real Distributed Sensing Benchmark}
\label{app:real-data}

This section presents real-data-specific implementation details and additional analysis results that complement the Real Distributed Sensing Benchmark in the main text.
First, we describe in detail the CHL dataset, the fixed soft sensor, source-wise communication costs, and the score instantiation for each comparison policy.
We then report priority-alignment and decision-level recovery results for all policies based on policy-conditioned retrospective marginal reductions, and analyze how effectively the score-level priorities of FSR-PS translate into actual constrained scheduling decisions.

\subsection{CHL Dataset and Soft-Sensor Configuration}
We use the Chlorophyll (CHL) dataset as the primary evaluation dataset.
This dataset consists of water-quality measurements collected from the Conchas reservoir, located in the Mi{\~n}o--Sil river basin district of northwestern Galicia.
The dataset includes measurements related to pH, electrical conductivity, water temperature, and Chlorophyll, and features are constructed for each variable using statistics such as the mean, standard deviation, median, minimum, and maximum.
Sensors were installed approximately $1$m below the water surface and collected data at 15-minute intervals; missing values were imputed through linear interpolation, and all input features were normalized to the range $[0,1]$.
We use the $K=29$ and $T=40000$ settings in the main text, with the current Chlorophyll value as the contemporaneous prediction target.
The soft sensor is implemented as a PyTorch-based deep ensemble that averages the predictions of 10 independently trained DNNs and remains fixed during online scheduling.
After preprocessing, we trained the soft sensor on the training set and used samples from that set to calibrate the SHAP importance values. We then evaluated the scheduler on a disjoint test set, keeping both the predictor and the SHAP importance values fixed.

\subsection{Communication and Channel Setting}

\paragraph{Source-wise communication cost assignment.}

Each source $k\in\{1,\ldots,K\}$ is assigned a time-invariant, heterogeneous communication cost $c_k>0$.
Before the evaluation, the source-wise costs are independently sampled once from the uniform range $[0.46,\,0.71]$ and then fixed throughout all experimental runs.
The same sampled cost realization is used for every policy to ensure that performance differences are attributable to scheduling decisions rather than differences in communication-cost assignments.

\paragraph{Channel reliability and shared transmission traces.}
The instantaneous channel reliability of each source--slot pair is generated using a temporal-Beta channel model.
Specifically, let $\bar p$ denote the long-term average reliability and $\kappa_{\mathrm{ch}}$ denote the Beta concentration parameter; then,
\begin{equation}
    p_{k,t}
    \sim
    \operatorname{Beta}
    \left(
    \bar p\kappa_{\mathrm{ch}},
    (1-\bar p)\kappa_{\mathrm{ch}}
    \right),
    \label{eq:app-real-channel-probability}
\end{equation}
where $\bar p=0.5$ and $\kappa_{\mathrm{ch}}=2.0$ are set in all experiments.
Accordingly, $p_{k,t}$ varies across sources and slots while satisfying $\mathbb{E}[p_{k,t}]=\bar p$.
At each slot, the instantaneous reliability vector $\mathbf p_t=(p_{1,t},\ldots,p_{K,t})$ is observed before the source-selection action, and policies that do not use instantaneous CSI simply ignore it.
The transmission outcome is generated using $\omega_{k,t}\sim\operatorname{Uniform}(0,1)$, which is independent of $p_{k,t}$ and of all other source--slot pairs, as
\begin{equation}
    \xi_{k,t}
    =
    \mathbf{1}\{\omega_{k,t}<p_{k,t}\}.
    \label{eq:app-real-channel-outcome}
\end{equation}
Accordingly, the actual successful-refresh indicator for the refresh action $q_{k,t}^{\pi}$ requested by policy $\pi$ is $q_{k,t}^{\pi}\xi_{k,t}$.
Under the same experimental setting, all policies use identical $\{p_{k,t}\}$ and $\{\xi_{k,t}\}$ traces.
Therefore, performance differences across policies arise not from differences in exogenous channel realizations, but from differences in source-selection decisions made under the same instantaneous channel conditions.
However, because the selected actions differ, the realized successful refreshes, cached inputs, AoI values, and subsequent priority-score trajectories are formed differently across policies.

\paragraph{Real-benchmark policy instantiation.}

For the Real Distributed Sensing Benchmark, we precompute the time-invariant nonnegative quantity $S_k$ used in the prediction-sensitivity component of the common evaluation protocol using SHAP-based feature importance obtained from the fixed soft sensor.
Specifically, let $\zeta_{k,n}^{\mathrm{SHAP}}$ denote the SHAP attribution of feature $k$ in the ensemble-mean prediction of the soft sensor for sample $n$ in the calibration sample set $\mathcal{I}_{\mathrm{SHAP}}$. We compute the mean absolute SHAP importance as
\begin{equation}
    I_k^{\mathrm{SHAP}}
    =
    \frac{1}{|\mathcal{I}_{\mathrm{SHAP}}|}
    \sum_{n\in\mathcal{I}_{\mathrm{SHAP}}}
    \left|
        \zeta_{k,n}^{\mathrm{SHAP}}
    \right|.
    \label{eq:app-real-shap-importance}
\end{equation}
In this benchmark, we set $S_k=I_k^{\mathrm{SHAP}}$, and compute the normalized static prediction-sensitivity factor $\widehat s_k$ by applying the common sum normalization in Eq.~\eqref{eq:common-sensitivity-normalization}.

The online update of the temporal-variability estimate and the pre-decision AoI normalization follow the common evaluation protocol, with $\beta_v=0.7$, $V_{\max}=1.0$, and $A_{\max}=T=40000$.

FSR-PS uses the raw priority score obtained by combining the normalized static prediction sensitivity, normalized pre-decision AoI, and normalized online temporal variability:
\begin{equation}
    u_{k,t}^{\mathrm{FSR\text{-}PS}}
    =
    \left(\widehat{s}_k+\epsilon_f\right)^{\alpha}
    \left(\widehat{a}_{k,t}+\epsilon_f\right)^{\beta}
    \left(\widehat{v}_{k,t}+\epsilon_f\right)^{\gamma}
    \label{eq:app-real-fsr-ps-raw}
\end{equation}
We selected the FSR-PS score exponents based on prediction MAE across budgets and cost–budget deviation.
Here, we set
\begin{equation}
    \alpha=1.2,\qquad
    \beta=0.9,\qquad
    \gamma=0.2,\qquad
    \epsilon_f=10^{-6}.
\end{equation}
Age-PS, Sens-PS, and Var-PS use the AoI-only, sensitivity-only, and variability-only single-component ablations, respectively, defined in the common evaluation protocol.
The control parameter for all policies using the common DPP controller is set to $V_{\mathrm{DPP}}=1000$.
For the fixed-budget policy comparison and the policy-conditioned retrospective alignment/recovery results, we use $\eta=1.18$, while Random and RR select exactly $m=2$ sources at each slot.

\paragraph{Policy-conditioned retrospective marginal reduction.}

In this real-data diagnostic, we evaluate the counterfactual one-step successful-refresh benefit of each source with respect to the pre-decision cached input at slot $t$.
Let $\widetilde{\mathbf{x}}_{\pi,t}$ denote the pre-decision cached input of policy $\pi$, i.e., the cached input before the action and transmission outcome at slot $t$ are incorporated.
For the scalar-output real-data experiment, we define the per-slot stale-input prediction discrepancy for a candidate cached input $\widetilde{\mathbf{x}}$ as
\begin{equation}
    d_t(\widetilde{\mathbf{x}})
    \coloneqq
    \left|
    f(\mathbf{x}_t)-f(\widetilde{\mathbf{x}})
    \right|.
\end{equation}
This quantity is intended to diagnose the source-wise refresh benefit at the frozen pre-decision cached state, unlike the reporting discrepancy, which is computed using the post-refresh cached input that reflects the actual action and realized transmission outcome.
For source $k$, we use the counterfactual cached input
$\widetilde{\mathbf{x}}_{(k\leftarrow x_{k,t}),t}^{\pi}$, which assumes that only source $k$ is successfully refreshed with its current observation $x_{k,t}$.
Its $j$th component is defined as
\begin{equation}
    \left[
        \widetilde{\mathbf{x}}_{(k\leftarrow x_{k,t}),t}^{\pi}
    \right]_j
    =
    \begin{cases}
        x_{k,t}, & j=k,\\
        \widetilde{x}_{j,t}^{\pi}, & j\neq k
    \end{cases}
\end{equation}
Accordingly, the retrospective one-step marginal reduction of source $k$ is computed as
\begin{equation}
    \Delta_{k,t}^{\pi}
    \coloneqq
    d_t(\widetilde{\mathbf{x}}_{t}^{\pi})
    -
    d_t\!\left(
        \widetilde{\mathbf{x}}_{(k\leftarrow x_{k,t}),t}^{\pi}
    \right)
\end{equation}
Therefore, $\Delta_{k,t}^{\pi}>0$ indicates that a successful refresh of source $k$ could have reduced the stale-input prediction discrepancy at that slot.
Because each policy forms a different closed-loop cached-state trajectory, $\Delta_{k,t}^{\pi}$ is a policy-conditioned counterfactual diagnostic conditioned on the pre-decision cached state formed by policy $\pi$.
All $\Delta_{k,t}^{\pi}$ values are computed offline using the fully fresh feature vector $\mathbf{x}_t$ after the closed-loop trajectory has been generated, and are not used in online scheduling decisions.

\paragraph{Positive retrospective reference relevance.}

For the priority-alignment and recovery diagnostics in the real-data experiment, the positive retrospective marginal gain of source $k$ at slot $t$ under policy $\pi$ is defined as the positive part of the retrospective marginal reduction:
\begin{equation}
    h_{k,t}^{\pi}
    \coloneqq
    \left[
        \Delta_{k,t}^{\pi}
    \right]_{+}.
    \label{eq:app-real-positive-marginal-gain}
\end{equation}
Accordingly, $h_{k,t}^{\pi}$ is used as the reference relevance for the real distributed sensing benchmark in Eq.~\eqref{eq:common_reference_relevance} of the common priority-alignment metrics.
That is, positive reference relevance is assigned only to sources whose
counterfactual successful refresh can reduce the pre-decision discrepancy.

\paragraph{Policy-conditioned ranking diagnostics.}

We next define the policy-conditioned retrospective ranking diagnostics.
Let $\sigma_{t}^{\pi}(1),\ldots,\sigma_{t}^{\pi}(K)$ denote the raw priority-score ordering of policy $\pi$ defined for the common CER, and let $\rho_{t}^{\pi}(1),\ldots,\rho_{t}^{\pi}(K)$ denote the reference ordering of the positive retrospective marginal gains $h_{k,t}^{\pi}$ in descending order:
\begin{equation}
    \rho_{t}^{\pi}(1),\ldots,\rho_{t}^{\pi}(K)
    =
    \operatorname{argsort}^{\downarrow}_{k}
    \left(
        h_{k,t}^{\pi}
    \right).
    \label{eq:app-real-reference-ordering}
\end{equation}
Ties are resolved using a deterministic tie-breaking rule fixed commonly across all policies.
For score-based policies, the top-$\kappa_{\mathrm{align}}$ priority set uses
$\mathcal{P}_{t}^{\pi}$ defined in the common metrics.
Meanwhile, the actual selection set for Random and RR is defined as
\begin{equation}
    \mathcal{S}_{t}^{\pi}
    \coloneqq
    \left\{
        k:q_{k,t}^{\pi}=1
    \right\}
\end{equation}
Accordingly, we define the comparison set indicating how well the actual priority or selection captures the retrospective top-$\kappa_{\mathrm{align}}$ sources as
\begin{equation}
    \mathcal{A}_{t}^{\pi}
    \coloneqq
    \begin{cases}
        \mathcal{P}_{t}^{\pi},
        & \text{for score-based policies},\\
        \mathcal{S}_{t}^{\pi},
        & \text{for Random and RR}
    \end{cases}
\end{equation}
Agree is computed as the proportion of the retrospective reference-optimal top-$\kappa_{\mathrm{align}}$ set captured by this comparison set:
\begin{equation}
    \mathrm{Agree}_{t}^{\pi}
    =
    \frac{
        \left|
            \mathcal{A}_{t}^{\pi}
            \cap
            \mathcal{O}_{t}^{\pi}
        \right|
    }{
        \kappa_{\mathrm{align}}
    }.
    \label{eq:app-real-agreement}
\end{equation}
For mAP computation, we treat the retrospective reference-optimal top-$\kappa_{\mathrm{align}}$ set
$\mathcal{O}_{t}^{\pi}$ as the relevant source set.
For the $j$th source in the policy-induced ordering, we define the relevance indicator as
\begin{equation}
    r_{j,t}^{\pi}
    \coloneqq
    \mathbf{1}
    \left\{
        \sigma_{t}^{\pi}(j)
        \in
        \mathcal{O}_{t}^{\pi}
    \right\},
    \qquad
    j=1,\ldots,\kappa_{\mathrm{align}} .
    \label{eq:app-real-rank-relevance}
\end{equation}
Thus, a source is counted as relevant if it belongs to the retrospective top-$\kappa_{\mathrm{align}}$ reference set, regardless of whether its exact rank position matches the reference ordering.
The average precision at slot $t$ is then computed over the top-$\kappa_{\mathrm{align}}$ policy ranking as
\begin{equation}
    \mathrm{AP}_{t}^{\pi}
    =
    \frac{1}{\kappa_{\mathrm{align}}}
    \sum_{j=1}^{\kappa_{\mathrm{align}}}
    r_{j,t}^{\pi}
    \left(
        \frac{1}{j}
        \sum_{\ell=1}^{j}
        r_{\ell,t}^{\pi}
    \right).
    \label{eq:app-real-ap}
\end{equation}
In addition, NDCG jointly accounts for the magnitude of the positive
retrospective marginal gains and their ranking positions, and is defined as
follows:
\begin{equation}
\begin{aligned}
    \mathrm{DCG}_{t}^{\pi}@\kappa_{\mathrm{align}}
    &=
    \sum_{j=1}^{\kappa_{\mathrm{align}}}
    \frac{
        h_{\sigma_{t}^{\pi}(j),t}^{\pi}
    }{
        \log_2(j+1)
    }, \\
    \mathrm{IDCG}_{t}^{\pi}@\kappa_{\mathrm{align}}
    &=
    \sum_{j=1}^{\kappa_{\mathrm{align}}}
    \frac{
        h_{\rho_{t}^{\pi}(j),t}^{\pi}
    }{
        \log_2(j+1)
    }, \\
    \mathrm{NDCG}_{t}^{\pi}@\kappa_{\mathrm{align}}
    &=
    \frac{
        \mathrm{DCG}_{t}^{\pi}@\kappa_{\mathrm{align}}
    }{
        \mathrm{IDCG}_{t}^{\pi}@\kappa_{\mathrm{align}}
        + \epsilon
    }.
\end{aligned}
\end{equation}
The final reported values are computed by taking the slot-wise average over the evaluation horizon.

\paragraph{Decision-level recovery diagnostics.}

Alignment metrics evaluate how well the priority ordering or actual selection set captures retrospective reference sources.
In contrast, Scheduled Recovery and Successful Recovery are policy-level metrics that diagnose the recovery quality of the cost-constrained scheduling action itself.
Here, $q_{k,t}^{\pi}\in\{0,1\}$ indicates whether policy $\pi$ requests a
refresh from source $k$ at slot $t$, and the communication cost of the
corresponding scheduling action is defined as
\begin{equation}
    C_{t}^{\pi}
    =
    \sum_{k=1}^{K}q_{k,t}^{\pi}c_k.
\end{equation}
Let $\mathcal{Z}_{t}^{\pi}$ denote the set of binary scheduling actions whose
communication cost does not exceed that of the action selected by policy $\pi$:
\begin{equation}
    \mathcal{Z}_{t}^{\pi}
    \coloneqq
    \left\{
        \mathbf{z}\in\{0,1\}^{K}:
        \sum_{k=1}^{K}z_k c_k
        \le C_t^\pi
    \right\}.
    \label{eq:app-real-recovery-feasible-set}
\end{equation}
First, Scheduled Recovery evaluates how well the source set scheduled by a
policy captures positive retrospective marginal gains before the current-slot
transmission outcomes are realized.
Specifically, it is defined by normalizing the gain captured by the source set actually selected by the policy by the oracle gain achievable under the same communication-cost limit:
\begin{equation}
    \mathrm{Sched}_{t}^{\pi}
    =
    \frac{
        \sum_{k=1}^{K}q_{k,t}^{\pi}h_{k,t}^{\pi}
    }{
        \displaystyle
        \max_{\mathbf{z}\in\mathcal{Z}_{t}^{\pi}}
        \sum_{k=1}^{K}z_k h_{k,t}^{\pi}
        +\epsilon
    }.
    \label{eq:app-real-scheduled-recovery}
\end{equation}
In contrast, Successful Recovery evaluates how effectively the same scheduling decision recovers positive retrospective marginal gains when source--slot-specific channel conditions are taken into account.
Let $p_{k,t}$ denote the channel success probability of source $k$ at slot $t$. Successful Recovery is defined as
\begin{equation}
    \mathrm{Succ}_{t}^{\pi}
    =
    \frac{
        \sum_{k=1}^{K}
        q_{k,t}^{\pi}p_{k,t}h_{k,t}^{\pi}
    }{
        \displaystyle
        \max_{\mathbf{z}\in\mathcal{Z}_{t}^{\pi}}
        \sum_{k=1}^{K}
        z_k p_{k,t}h_{k,t}^{\pi}
        +\epsilon
    }.
    \label{eq:successful_recovery}
\end{equation}
The final reported values of both metrics are computed by taking the slot-wise average over the evaluation horizon.
That is, for score-based DPP policies, Scheduled Recovery measures the recovery quality of the final scheduling decision, which reflects not only the raw priority scores but also the virtual-queue price, source-wise communication costs, and feasible-set constraints.
Successful Recovery represents the channel-aware recovery quality that additionally accounts for source--slot-specific channel conditions.
Whereas CER evaluates how well the top-$\kappa_{\mathrm{align}}$ sources in the priority ordering capture the reference relevance, these two recovery metrics evaluate how effectively such priorities or selections translate into recovery through actual cost-constrained refresh decisions and wireless channels.

\subsection{Policy-Conditioned Alignment and Recovery Results}

While the main text reports the key alignment and recovery metrics, here we present the full policy-conditioned retrospective alignment and recovery results for all comparison policies.
All metrics are computed on the cache and AoI trajectories induced by each policy itself.
Accordingly, these results should be interpreted not as a trajectory-independent score comparison that evaluates all policies on an identical trajectory, but as policy-conditioned diagnostics conditioned on the closed-loop states actually experienced by each policy.
\begin{table}[t]
    \centering
    {\small
    \setlength{\tabcolsep}{2.3pt}
    \begin{tabular}{lcccccc}
        \toprule
        Policy
        & Agree$\uparrow$
        & mAP$\uparrow$
        & NDCG$\uparrow$
        & CER$\uparrow$
        & Sched.$\uparrow$
        & Succ.$\uparrow$ \\
        \midrule
        Random
        & 0.0695
        & 0.0466
        & 0.0637
        & 0.0815
        & 0.0793
        & 0.0773 \\
        RR
        & 0.0840
        & 0.0612
        & 0.0706
        & 0.0881
        & 0.0832
        & 0.0828 \\
        Sens-PS
        & 0.0882
        & 0.0870
        & 0.1944
        & 0.1609
        & 0.2563
        & 0.2799 \\
        Var-PS
        & 0.2317
        & 0.1878
        & 0.3505
        & 0.3480
        & 0.3181
        & 0.3728 \\
        Age-PS
        & 0.1430
        & 0.0949
        & 0.0749
        & 0.0934
        & 0.1153
        & 0.1913 \\
        Whittle
        & 0.1392
        & 0.0913
        & 0.0780
        & 0.0969
        & 0.1078
        & 0.1728 \\
        LinUCB
        & 0.2391
        & 0.2305
        & 0.5008
        & 0.4618
        & 0.6952
        & 0.7491 \\
        FSR-PS
        & \textbf{0.3384}
        & \textbf{0.3148}
        & \textbf{0.7353}
        & \textbf{0.7184}
        & \textbf{0.7927}
        & \textbf{0.9140} \\
        \bottomrule
    \end{tabular}
    }
    \caption{Policy-conditioned retrospective alignment and recovery on the real distributed sensing benchmark at $\eta=1.18$, $\bar p=0.5$, and $\kappa_{\mathrm{align}}=3$.}
    \label{tab:app-real-full-alignment}
\end{table}
FSR-PS achieves the highest values among all comparison policies not only in Agree and mAP, but also in NDCG and CER in Table~\ref{tab:app-real-full-alignment}.
The high Agree and mAP values indicate that the priority ordering of FSR-PS is closely aligned with the retrospective top-$\kappa_{\mathrm{align}}$ sources.
Moreover, the high NDCG indicates that sources with large positive retrospective marginal gains are placed near the top of the ordering, while the high CER shows that the top-$\kappa_{\mathrm{align}}$ sources capture the largest proportion of the positive marginal gains.
Therefore, the plug-in score of FSR-PS not only overlaps with the reference top-$\kappa_{\mathrm{align}}$ sources, but also effectively prioritizes sources with large retrospective marginal gains.

FSR-PS also achieves the highest Scheduled Recovery and Successful Recovery.
This indicates that its score-level priority continues to capture large positive marginal gains even after source-wise communication costs and the DPP constraint are incorporated into the actual scheduling decision.
Moreover, its highest Successful Recovery, which additionally accounts for the instantaneous channel reliability of the selected source--slot pairs, shows that FSR-PS is closest to the channel-aware oracle.

LinUCB records the second-highest values in all alignment and recovery metrics.
This indicates that online contextual reward learning can identify, to a considerable extent, sources with large marginal gains in the closed-loop states induced by each policy.
However, the persistent gap from FSR-PS across all metrics suggests that learning one-step update values alone is insufficient to form priority orderings and constrained recovery decisions as consistently as FSR-PS, which structurally combines prediction relevance, time-varying staleness, and observed variability.
Across seven runs on a single CPU thread, mean online time was $0.973$~ms/slot for FSR-PS and $1.182$~ms/slot for LinUCB. FSR-PS's factorized score needs no online reward learning and can thus be preferable with sparse successful-reception feedback or limited compute.

Var-PS records higher Agree, mAP, NDCG, and CER than Age-PS and Whittle.
This shows that temporal variability provides useful information for identifying some sources with large positive marginal gains.
However, its Scheduled Recovery and Successful Recovery are substantially lower than those of FSR-PS and LinUCB.
This indicates that variability alone is insufficient to consistently select high-gain sources and translate such priorities into efficient constrained scheduling decisions that also account for channel conditions.

Sens-PS achieves higher NDCG and CER than Age-PS and Whittle.
This suggests that static sensitivity is useful for capturing some high-gain sources.
In contrast, its low Agree and mAP indicate that static relevance alone cannot sufficiently reflect refresh urgency that evolves over time.

Although Age-PS and Whittle exhibit some differences in the detailed metrics, they show similarly low overall alignment and recovery results.
This suggests that age-based urgency is useful for maintaining input freshness, but is limited in directly identifying sources whose refreshes can substantially reduce the downstream prediction discrepancy.
The low metric values of Random and RR likewise confirm that source selection without prediction-aware priority is only weakly aligned with retrospective marginal gains.

Overall, FSR-PS not only most effectively prioritizes sources with large retrospective marginal gains at the score level, but also maintains this prioritization consistently in cost-constrained scheduling decisions and channel-aware recovery.
This supports that the plug-in score of FSR-PS, which combines prediction sensitivity, time-varying staleness, and observed variability, more reliably identifies and exploits refresh opportunities that reduce downstream prediction discrepancy than simple freshness-based or single-component heuristics.

\subsection{Sensitivity to the Primal--Dual Parameter $V$}
\label{app:real-v-sweep}

We examine how the primal--dual parameter $V$ affects prediction discrepancy and communication cost on the CHL benchmark.
We fix $\eta=1.18$, $\bar p=0.5$, and $T=40{,}000$, and evaluate 11 values of $V$ from $0.01$ to $1000$.
The pretrained predictor, score parameters, source-wise costs, and feature and channel traces are shared across all values of $V$.

\begin{figure}[t]
    \centering
    \includegraphics[width=\columnwidth]
    {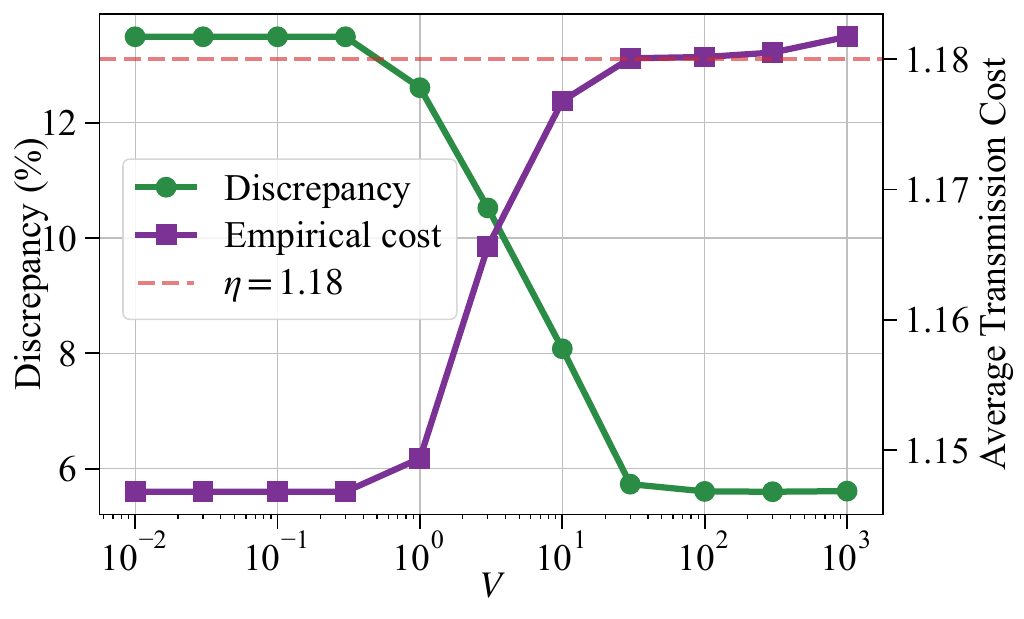}
    \caption{Normalized stale-input prediction discrepancy and average transmission cost versus $V$ on the real distributed sensing benchmark.}
    \label{fig:real-v-sweep}
\end{figure}

In Figure~\ref{fig:real-v-sweep}, the left and right axes show normalized stale-input prediction discrepancy and average transmission cost, respectively.
The dashed horizontal line indicates the budget $\eta=1.18$.
As $V$ increases from $0.01$ to $100$, prediction discrepancy decreases substantially while average communication cost approaches the budget.
For $V\geq100$, the discrepancy reaches a plateau with only minor fluctuations, indicating limited additional prediction benefit.
The default setting $V=1000$ lies within this performance plateau.
The reported costs are finite-horizon empirical averages and exhibit a small budget excess at large $V$.

At a fixed virtual-queue level, a larger $V$ gives greater weight to the estimated refresh value, whereas a smaller $V$ favors lower communication spending.
The observed plateau suggests that increasing $V$ beyond approximately $100$ provides limited additional prediction benefit under this setting.
In practice, $V$ can be selected according to the application's prediction and communication priorities.

\subsection{Evaluation on Additional Real-World Datasets}
\label{app:additional-real-data}

To examine whether the performance gains observed on CHL extend to other prediction tasks, we evaluate FSR-PS on two additional real-world datasets.
The LK dataset contains water-quality measurements collected from Eagle Mountain Lake in Texas between April and October 2019, and is used to predict dissolved oxygen from nine input features.
The UFD dataset contains air-quality measurements collected in Seoul during 2020, and is used to predict ultrafine dust from twelve input features.
Each dataset uses its own pretrained predictor, which remains fixed during online scheduling.

We follow the CHL evaluation protocol with $T=40{,}000$, $V=1000$, and $\bar p=0.5$.
The four budget sets use $\eta\in\{0.60,1.18,1.77,2.37\}$ for controller-based policies and $m\in\{1,2,3,4\}$ for Random and RR, respectively.
Within each channel seed, all policies share the same input traces, source-wise costs, and channel realizations.
The reported curves show mean results over five channel seeds.

\begin{figure}[t]
    \centering
    \includegraphics[width=0.86\columnwidth]
    {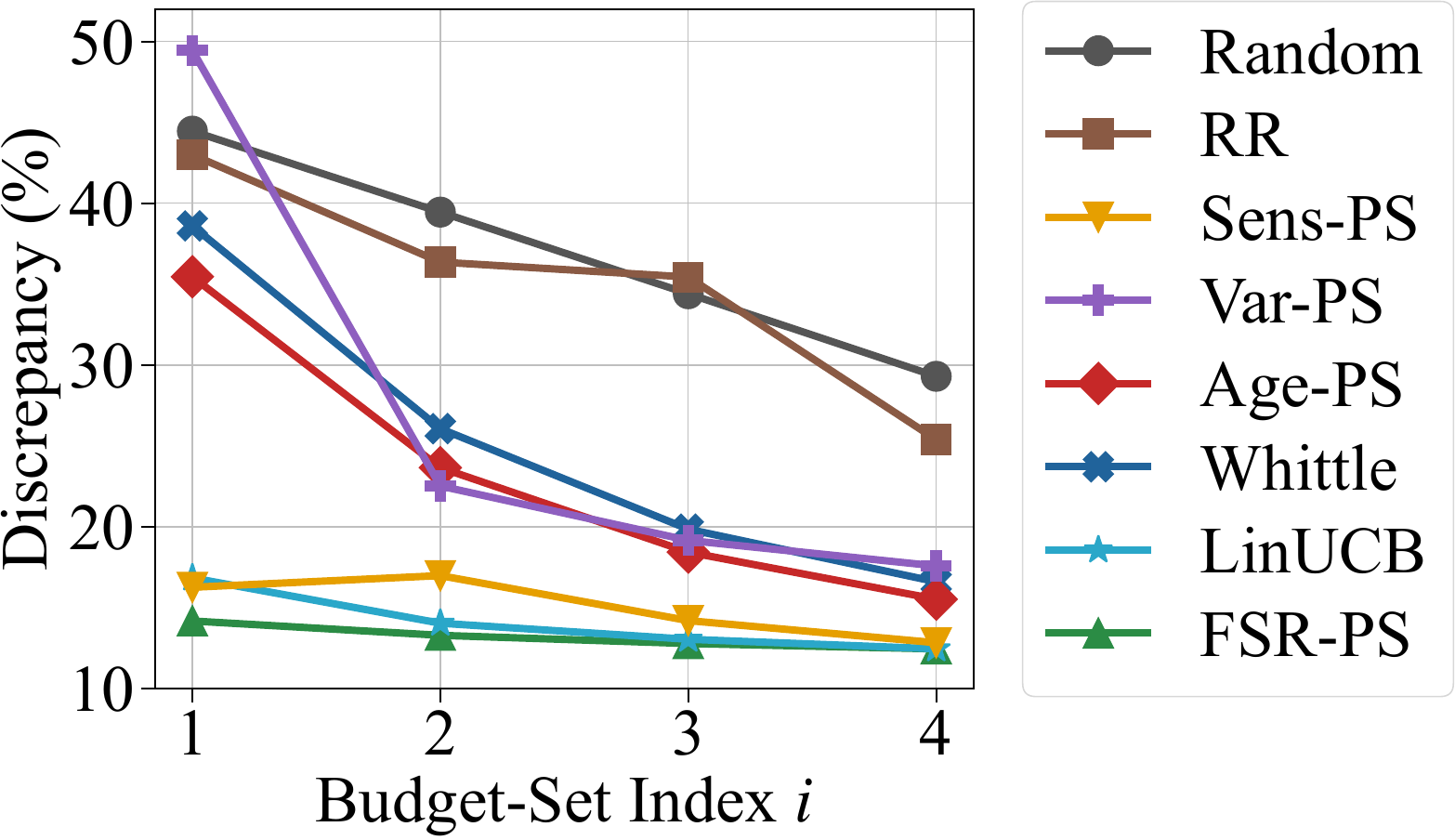}
    \caption{Normalized stale-input prediction discrepancy across budget sets on the LK dataset.}
    \label{fig:lk-budget-gap}
\end{figure}

\begin{figure}[t]
    \centering
    \includegraphics[width=0.86\columnwidth]
    {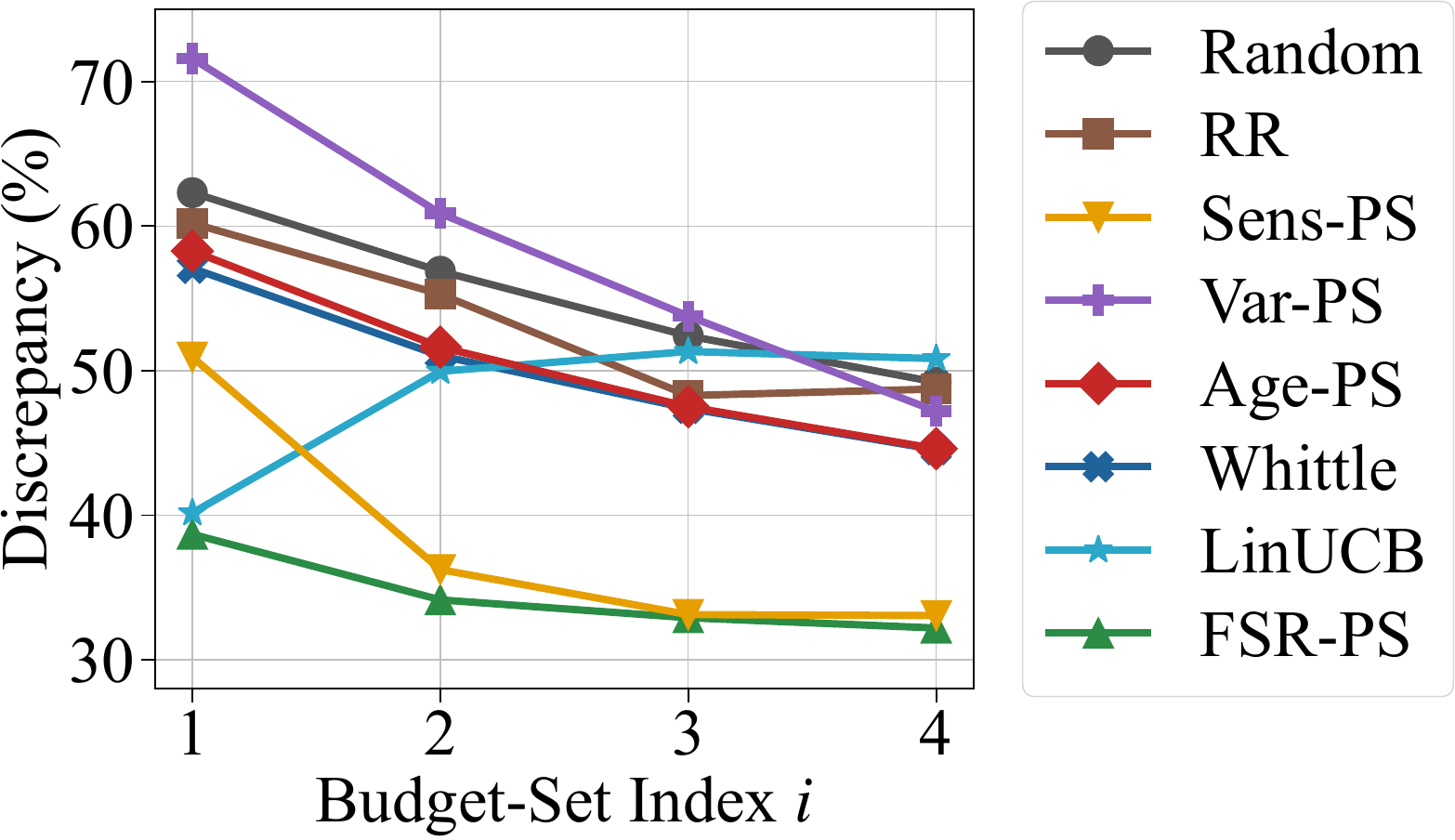}
    \caption{Normalized stale-input prediction discrepancy across budget sets on the UFD dataset.}
    \label{fig:ufd-budget-gap}
\end{figure}

Figures~\ref{fig:lk-budget-gap} and~\ref{fig:ufd-budget-gap} show that FSR-PS achieves the lowest mean discrepancy among the evaluated policies at every budget set in both datasets.
On LK, its advantage is clearest under the tightest budget and narrows as more communication resources become available.
At $i=4$, LinUCB achieves nearly the same mean discrepancy as FSR-PS.
On UFD, FSR-PS maintains its advantage across the evaluated budgets, with Sens-PS becoming the closest alternative at $i\in\{2,3,4\}$.
At the representative budget set \(i=2\), FSR-PS outperforms LinUCB and Age-PS on every evaluated channel seed in both datasets, while keeping mean communication costs close to the prescribed budget.

\end{document}